\pdfoutput=1
\documentclass[11pt]{article}
\usepackage{paper}
\usepackage{newfloat}
\usepackage{placeins}

\DeclareFloatingEnvironment[fileext=loa,listname={List of Algorithms},name=Algorithm,placement=t]{algfloat}
\crefname{algfloat}{Algorithm}{Algorithms}
\Crefname{algfloat}{Algorithm}{Algorithms}

\newif\ificml
\icmlfalse
\newenvironment{widefig}{\begin{figure}[t]}{\end{figure}}

\newenvironment{singlealg}{\begin{algfloat}[t]}{\end{algfloat}}

\title{Implicit Orthogonal Routing in LoRA Merging}
\author{Gal Aharoni \qquad Lior Wolf \texorpdfstring{\\[0.25em]{\normalsize Tel Aviv University}}{}}
\hypersetup{pdfauthor={Gal Aharoni, Lior Wolf}}
\date{December 2026}

\begin{document}
\maketitle

\begin{abstract}

Low-Rank Adaptation (LoRA) makes it cheap to fine-tune a language model for many separate tasks, but serving all those adapters requires storing every adapter and routing each request. Merging them into one static LoRA removes this overhead, yet existing mergers lose accuracy as more tasks are added. We analyze this interference and show how activation-space Gram merging resolves it by using input directions that every solo adapter ignores as implicit linear filters, while keeping its update inside their shared output space. From this analysis, we introduce \textsc{SLR-Merge}, a gradient-free method that calibrates on prompts and short self-generated answers and compresses directly in that output space into one LoRA of any target rank. Across three language models and twelve tasks, \textsc{SLR-Merge} achieves state-of-the-art performance for static single-LoRA merging and outperforms data-free dynamic routing, while closely approaching separate per-task adapters at a fraction of their storage.

\end{abstract}

\section{Introduction}
\label{sec:intro}

Low-Rank Adaptation \citep[LoRA;][]{hu2021lora} makes it cheap to adapt a frozen large language model (LLM) to a new task by training a small rank-$r$ weight update. In practice, a single base model is often paired with many such task-specific adapters. Serving all $K$ adapters together, however, is costly: adapter memory grows with $K$, and at inference time the system must either know which task a request belongs to or run a dynamic router \citep{ostapenko2024arrow,hypertune2026,zhang2026composable}.

Model merging offers a simpler way to serve them: combine the $K$ adapters into a single static LoRA of chosen rank $r_M$ on the frozen base model. A single merged LoRA needs no runtime router and keeps adapter storage constant instead of linear in the number of adapters, with $r_M$ trading storage for accuracy (from one adapter's footprint at $r_M = r$ up to wider ranks). In practice, however, methods that combine adapter weights directly (such as averaging, task arithmetic, or spectral alignment) lose accuracy rapidly as $K$ grows, even when the adapters are nearly orthogonal in weight space \citep{ilharco2022editing,yadav2023tiesmerging,marczak2025no}. The failure happens in activation space \citep{zhu2026reading}: because all tasks run on the same base model, inputs from one task also activate the hidden directions read by other adapters, so a weight-only merger lets unrelated adapters fire on the wrong inputs and interfere with the intended output.

A strong training-free way to reduce this interference is to borrow activation-space Gram merging from full-model merging. \textsc{RegMean} \citep{jin2022dataless} fits each layer in closed form from unlabeled per-task activation statistics (input Gram matrices) so it matches each task's outputs on its own inputs, and \textsc{RegMean++} \citep{nguyen2025regmean} applies this sequentially through already-merged blocks. Because these methods were designed for full-model merging rather than generative single-LoRA serving, two problems remain: prompt-only calibration misses the activations seen during decoding, and standard solvers form dense weights even though the merged LoRA solution has rank at most $Kr$ inside the shared output span.

We explain why Gram merging separates tasks and fix both problems. Because $Kr$ is small relative to layer width, solo adapters read only a tiny input subspace and ignore the rest. Gram merging uses those unread directions as implicit linear filters, exploiting task-dependent correlations with the read directions to recover each adapter's output while writing strictly inside the shared output span (\Cref{fig:overview}). We call this \emph{implicit orthogonal routing}.

Our method, \textsc{SLR-Merge} (Schur Low-Rank Rollout Merge), makes a few changes to \textsc{RegMean++}. Each solo adapter greedily generates short continuations from a small set of unlabeled prompts, and we weight prompt and generation activations equally when estimating each layer's input statistics so the filters cover decoding states. The solve and compression then run directly in the shared output span, returning one LoRA of any rank $r_M$.

\ificml\newpage\fi
To summarize, our contributions are:
\begin{enumerate}
\item \textbf{Theory.} A filter decomposition showing how unread input directions act as implicit linear filters, proving closed-form rank-constrained compression inside the shared output span without norm growth (\Cref{thm:output-span}), and quantifying via a Schur complement the exact loss of restricting a merger to the adapters' input span (\Cref{thm:routing}).
\item \textbf{Algorithm.} \textsc{SLR-Merge} (\Cref{alg:slr}), a label-free, gradient-free method requiring only a small set of unlabeled prompts per task that runs in minutes on one GPU and outputs one LoRA of any target rank $r_M$.
\item \textbf{Experiments.} Across three LLMs, 12 tasks, and 27 baselines, \textsc{SLR-Merge} sets the top static single-LoRA score: at $r_M = r$ (matching one adapter's storage), it beats every tested rank-matched static baseline and data-free \textsc{Arrow} ($+2.4$--$8.7$ percentage points, pp), while at $r_M = 4r$ (one third of separate-adapter storage) it stays within $1.0$--$4.3$ pp of 12 separate adapters. Knockouts, off-diagonal ablation controls, and held-out filter-selectivity probes confirm the routing mechanism.
\end{enumerate}

\section{Related Work}
\label{sec:related}

\paragraph{Weight-space, spectral, and in-span LoRA merging.}
Data-free weight mergers combine or prune updates directly \citep{wortsman2022model,ilharco2022editing,yadav2023tiesmerging,yu2023language,wang2024tall}, add per-task modulators when task IDs are known \citep{huang2024emrmerging}, or align singular directions across tasks \citep{stoica2024model,gargiulo2024tsv,marczak2025no,choi2024cart,tang2025opcm,wang2024lines,panariello2025accurate}. LoRA-specific variants build data-free input proxies (\textsc{WUDI}; \citealp{cheng2025whoever}), compress via shared Tucker bases (\textsc{CtM}; \citealp{he2026compress}), or remove output conflicts (\textsc{CAT Merging}; \citealp{sun2025cat}; \citealp{tang2026crowded}). Closest to our framing, \textsc{SSR-Merge} \citep{wei2026ssrmerge} casts LoRA merging as subspace signal routing inside the adapters' joint input span; in \Cref{sec:main-thm} we quantify the exact loss of remaining inside that input span.

\paragraph{Activation-space merging.}
\textsc{RegMean} \citep{jin2022dataless} and \textsc{RegMean++} \citep{nguyen2025regmean} provide our objective and sequential propagation, alongside activation-based drift correction and whitening \citep{buzzega2025rethinking,gu2026featcal,gargiulo2026task}. \textsc{CrossMean} \citep{eliasof2026crossmean} pairs merged and expert activations, which adds a base-weight term outside the adapters' shared output span and degrades low-rank compression (\Cref{sec:output-span}). Scalar or diagonal mergers \citep{nobari2025aim,lee2026labelfree,lee2026predicting,hidekel2026watch} lack off-diagonal routing filters, and \textsc{SkillVec} \citep{sharma2026skillvec} projects out base-model directions without inter-task filters. \citet{zhu2026reading} similarly finds that output-side conflict metrics fail to track merge collapse.

\paragraph{Compression, dynamic serving, and rollouts.}
Weighted low-rank truncation has been studied for model compression (\textsc{SVD-LLM}; \citealp{wang2024svdllm,wang2025svdllm}) and weighted LoRA merging (\textsc{LoRM}; \citealp{salami2024closedform}); our closed-form compression in \Cref{sec:output-span} solves the weighted objective in one step inside the shared output span without inverting the whitening factor. Dynamic systems such as \textsc{Arrow} \citep{ostapenko2024arrow} and prefix methods \citep{hypertune2026,zhang2026composable} trade storage or context length for accuracy. Self-generated calibration has been used for quantization/pruning \citep{williams2025selfcalibration} and filtered mixture-of-experts (MoE) routing \citep{huang2026harc}; here we use unfiltered solo rollouts and show prompt-free generation fails. Following \citet{tam2024realistic}, we separate multi-task union from simultaneous skill composition.

\section{Method}
\label{sec:theory}

We formulate LoRA merging as a layer-wise output-matching problem (\Cref{sec:setup-theory}), establish closed-form output-span compression (\Cref{sec:output-span}) and implicit orthogonal routing via unread input directions (\Cref{sec:main-thm}), and then present the complete \textsc{SLR-Merge} algorithm and its complexity (\Cref{sec:method}).

\subsection{Output-Matching Formulation and Filter Solution}
\label{sec:setup-theory}

Consider one linear projection with frozen weight $W_0\in\mathbb{R}^{d_{\mathrm{out}}\times d_{\mathrm{in}}}$ and $K$ task-specific LoRA updates $\Delta W_i=B_iA_i$, where $A_i\in\mathbb{R}^{r\times d_{\mathrm{in}}}$ reads an $r$-dimensional projection of the layer input $x\in\mathbb{R}^{d_{\mathrm{in}}}$ and $B_i\in\mathbb{R}^{d_{\mathrm{out}}\times r}$ writes the result into the output space. Taking the union of these spaces across all $K$ adapters defines two low-dimensional subspaces:
\begin{equation}
\label{eq:subspaces}
\ificml
\begin{aligned}
\mathcal{U}_B &:= \operatorname{col}\bigl([B_1,\dots,B_K]\bigr)\subseteq\mathbb{R}^{d_{\mathrm{out}}},\\
\mathcal{V}_A &:= \operatorname{col}\bigl([A_1^\top,\dots,A_K^\top]\bigr)\subseteq\mathbb{R}^{d_{\mathrm{in}}},
\end{aligned}
\else
\mathcal{U}_B := \operatorname{col}\bigl([B_1,\dots,B_K]\bigr)\subseteq\mathbb{R}^{d_{\mathrm{out}}},
\qquad
\mathcal{V}_A := \operatorname{col}\bigl([A_1^\top,\dots,A_K^\top]\bigr)\subseteq\mathbb{R}^{d_{\mathrm{in}}},
\fi
\end{equation}
with dimensions $r_B := \dim(\mathcal{U}_B) \le Kr$ and $r_A := \dim(\mathcal{V}_A) \le Kr$. By construction, every solo adapter's output $\Delta W_i x = B_i(A_i x)$ lies in the joint output span $\mathcal{U}_B$ and depends on $x$ only through its component in the joint input span $\mathcal{V}_A$; any component in the orthogonal complement $\mathcal{V}_A^\perp$ satisfies $A_i x = 0$ and is ignored by every solo adapter. When $Kr\ll d_{\mathrm{in}}$ (especially in wide multilayer perceptron (MLP) projections), $\mathcal{V}_A$ covers only a small fraction of $\mathbb{R}^{d_{\mathrm{in}}}$, leaving most input dimensions in $\mathcal{V}_A^\perp$ unused by the solo adapters (\Cref{fig:overview}).

\begin{widefig}
\centering
\includegraphics[width=\ificml 0.86\linewidth\else\linewidth\fi]{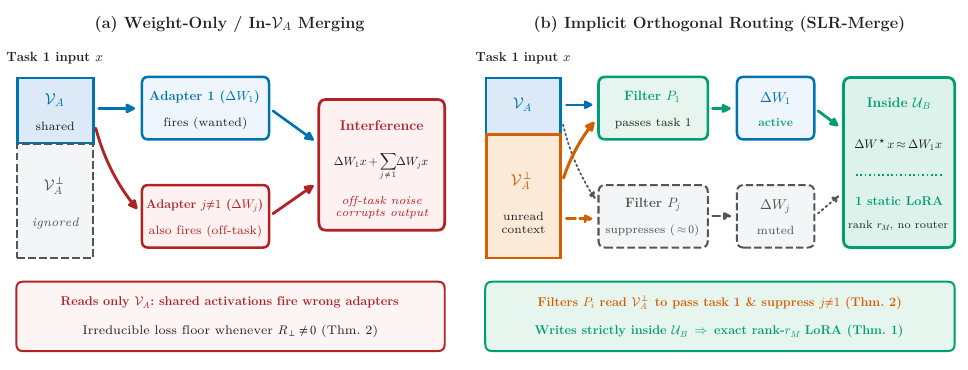}
\caption{\textbf{(a)} Weight-only and in-$\mathcal{V}_A$ mergers read only the shared input span $\mathcal{V}_A$, so inputs from task~1 also trigger unrelated adapters $j\neq 1$ and suffer an irreducible loss floor (\Cref{thm:routing}). \textbf{(b)} Gram merging (\textsc{SLR-Merge}) places linear input filters $P_i$ that read the unread complement $\mathcal{V}_A^\perp$ to pass task~1 and suppress $j\neq 1$, while writing strictly inside $\mathcal{U}_B$ so the merge compresses into one rank-$r_M$ LoRA (\Cref{thm:output-span}).}
\label{fig:overview}
\end{widefig}

\paragraph{Output-matching objective.}
For an input $x\sim\mathcal{D}_i$ from task $i$, the merged update $\Delta W$ should match solo adapter $i$'s output, $\Delta W x \approx \Delta W_i x$. Averaging the squared output error across tasks with weights $w_i\ge 0$ gives
\[
\ificml
\begin{aligned}
&\sum_{i=1}^K w_i\,\mathbb{E}_{x\sim\mathcal{D}_i}\!\bigl[\|\Delta W x - \Delta W_i x\|_2^2\bigr] \\
&\quad= \sum_{i=1}^K w_i\,\operatorname{tr}\!\bigl((\Delta W-\Delta W_i)\,G_i\,(\Delta W-\Delta W_i)^\top\bigr),
\end{aligned}
\else
\sum_{i=1}^K w_i\,\mathbb{E}_{x\sim\mathcal{D}_i}\!\bigl[\|\Delta W x - \Delta W_i x\|_2^2\bigr]
= \sum_{i=1}^K w_i\,\operatorname{tr}\!\bigl((\Delta W-\Delta W_i)\,G_i\,(\Delta W-\Delta W_i)^\top\bigr),
\fi
\]
which depends on each task's activations solely through the uncentered input second-moment (Gram) matrix $G_i := \mathbb{E}_{x\sim\mathcal{D}_i}[xx^\top]$. Following \textsc{RegMean}, we shrink off-diagonal entries by $\alpha\in[0,1]$ to form $\widehat{G}_i:=\alpha G_i+(1-\alpha)\operatorname{diag}(G_i)$ (recovering the exact expectation at $\alpha=1$). Writing $\|M\|_G^2:=\operatorname{tr}(MGM^\top)$ and adding a ridge penalty $\varepsilon>0$, the regularized objective is
\begin{equation}
\label{eq:gram-obj}
\mathcal{L}(\Delta W) := \sum_{i=1}^K w_i\,\bigl\|\Delta W-\Delta W_i\bigr\|_{\widehat{G}_i}^2 + \varepsilon\,\|\Delta W\|_F^2.
\end{equation}
\Cref{app:proofs} extends these results to include an optional zero-target off-domain penalty $\beta\|\Delta W\|_{\widehat{G}_0}^2$ ($\beta\ge 0$), used only in one ablation; our method sets $\beta=0$.

\paragraph{Closed-form filter solution.}
Define the regularized total Gram matrix $\widehat{G}_\varepsilon := \sum_i w_i\widehat{G}_i + \varepsilon I$ and its Cholesky factorization $\widehat{G}_\varepsilon = LL^\top$. Since $\widehat{G}_\varepsilon \succeq \varepsilon I \succ 0$, setting $\nabla_{\Delta W}\mathcal{L}(\Delta W)=0$ yields the unique minimizer
\begin{equation}
\label{eq:lmmse-filter}
\Delta W^\star = \sum_{i=1}^K \Delta W_i P_i, \qquad P_i := w_i\,\widehat{G}_i\,\widehat{G}_\varepsilon^{-1}.
\end{equation}
Each $P_i$ acts as a linear input filter placed in front of adapter $i$: at $\alpha=1$ with unit-sum weights, $P_i$ is the linear minimum-mean-square-error (LMMSE) filter that passes task $i$'s activations while suppressing other tasks, converging to an exact oblique projector when task input subspaces are disjoint (\Cref{app:proofs}).

\subsection{Output-Span Optimality and Low-Rank Compression}
\label{sec:output-span}

Because every $\Delta W_i = B_i A_i$ writes into $\mathcal{U}_B$, \eqref{eq:lmmse-filter} implies by inspection that $\operatorname{col}(\Delta W^\star)\subseteq\mathcal{U}_B$ and hence $\operatorname{rank}(\Delta W^\star)\le r_B\le Kr$. Assuming nontrivial adapters ($r_B\ge 1$; boundary cases in \Cref{app:proofs}), let $U_B$ be an orthonormal basis of $\mathcal{U}_B$, so that
\[
\Delta W^\star = U_B A_M^\star, \qquad A_M^\star := U_B^\top \Delta W^\star \in \mathbb{R}^{r_B\times d_{\mathrm{in}}}.
\]
\Cref{thm:output-span} shows that even under a target rank budget $r_M$, the optimal compressed LoRA stays inside $\mathcal{U}_B$ and has a closed-form singular value decomposition (SVD) solution.

\begin{theorem}[Output-span rank-constrained optimum]
\label{thm:output-span}
For every target rank $r_M\ge 0$, every minimizer of \eqref{eq:gram-obj} subject to $\operatorname{rank}(\Delta W)\le r_M$ satisfies $\operatorname{col}(\Delta W)\subseteq\mathcal{U}_B$. Let $\tilde{U}_{r_M}$ hold the leading $\min(r_M,\operatorname{rank}(A_M^\star L))$ left singular vectors of $A_M^\star L$. Then
\begin{equation}
\label{eq:chol-svd}
\Delta W^{(r_M)} := \bigl(U_B\tilde{U}_{r_M}\bigr)\bigl(\tilde{U}_{r_M}^\top A_M^\star\bigr)
\end{equation}
minimizes \eqref{eq:gram-obj} over $\operatorname{rank}(\Delta W)\le r_M$, with excess loss $\sum_{j>r_M}\sigma_j^2(A_M^\star L)$ over $\Delta W^\star$ and non-increasing Frobenius norm $\|\Delta W^{(r_M)}\|_F \le \|\Delta W^\star\|_F$.
\end{theorem}

Writing $Z = A_M L$ reduces weighted compression to a thin SVD of $Z^\star = A_M^\star L$ (Cholesky-SVD; \Cref{app:proofs}). Projecting back multiplies $A_M^\star$ by $\tilde{U}_{r_M}^\top$ rather than multiplying a truncated factor by $L^{-1}$, preventing norm growth even when $\widehat{G}_\varepsilon$ is ill-conditioned. By contrast, the cross-Gram normal equations of \textsc{CrossMean} \citep{eliasof2026crossmean} add a base-weight discrepancy term $W_0 D$ whose component outside $\mathcal{U}_B$ breaks \Cref{thm:output-span}'s low-rank guarantee (\Cref{app:proofs}).

\subsection{Implicit Orthogonal Routing via Unread Inputs}
\label{sec:main-thm}

Although each solo adapter ignores $\mathcal{V}_A^\perp$, the filters $P_i$ in \eqref{eq:lmmse-filter} do not. To quantify what reading $\mathcal{V}_A^\perp$ contributes, choose an orthogonal input basis $Q=[Q_\parallel, Q_\perp]$ whose first block $Q_\parallel$ spans $\mathcal{V}_A$ ($1\le r_A < d_{\mathrm{in}}$). Write $\Delta W_{i,\parallel}:=\Delta W_i Q_\parallel$, $\Delta W_\perp^\star:=\Delta W^\star Q_\perp$, and $(P_i)_{\parallel\perp}:=Q_\parallel^\top P_i Q_\perp$ for the corresponding input-basis blocks. Partitioning the total Gram matrix in this basis gives the Schur complement
\[
\ificml
\begin{aligned}
Q^\top \widehat{G}_\varepsilon Q &= \begin{pmatrix} G_{\parallel\parallel} & G_{\parallel\perp} \\ G_{\perp\parallel} & G_{\perp\perp} \end{pmatrix}, \\
S_{\perp\perp} &:= G_{\perp\perp} - G_{\perp\parallel} G_{\parallel\parallel}^{-1} G_{\parallel\perp} \succeq \varepsilon I.
\end{aligned}
\else
Q^\top \widehat{G}_\varepsilon Q = \begin{pmatrix} G_{\parallel\parallel} & G_{\parallel\perp} \\ G_{\perp\parallel} & G_{\perp\perp} \end{pmatrix},
\qquad
S_{\perp\perp} := G_{\perp\perp} - G_{\perp\parallel} G_{\parallel\parallel}^{-1} G_{\parallel\perp} \succeq \varepsilon I.
\fi
\]
Let $\Delta W_{\parallel,\mathrm{con}}^\star$ denote the coordinates of the best update restricted to read only $\mathcal{V}_A$ (closed form in \Cref{app:proofs}), and define its cross-subspace residual
\begin{equation}
\label{eq:r-perp}
R_\perp := \sum_{i=1}^K w_i\bigl(\Delta W_{i,\parallel} - \Delta W_{\parallel,\mathrm{con}}^\star\bigr)\,G_{i,\parallel\perp},
\end{equation}
where $G_{i,\parallel\perp} := Q_\parallel^\top \widehat{G}_i Q_\perp$ is task $i$'s coupling between read and unread directions.

\begin{theorem}[Implicit orthogonal routing and in-span loss floor]
\label{thm:routing}
In the basis $Q=[Q_\parallel, Q_\perp]$, the unread-input block of $\Delta W^\star$ satisfies
\begin{equation}
\label{eq:schur-perp}
\Delta W_\perp^\star = \sum_{i=1}^K \Delta W_{i,\parallel}(P_i)_{\parallel\perp} = R_\perp S_{\perp\perp}^{-1},
\end{equation}
and every merged update $\Delta W$ restricted to $\mathcal{V}_A$ ($\Delta W Q_\perp = 0$) satisfies
\begin{equation}
\label{eq:floor}
\mathcal{L}(\Delta W) - \mathcal{L}(\Delta W^\star) \;\ge\; \operatorname{tr}\!\bigl(R_\perp S_{\perp\perp}^{-1} R_\perp^\top\bigr),
\end{equation}
with equality at the best in-$\mathcal{V}_A$ update. This gap is strictly positive if and only if $R_\perp \neq 0$.
\end{theorem}

\Cref{thm:routing} characterizes when unread directions reduce loss and quantifies the exact gain: $R_\perp$ measures how the error of the best in-$\mathcal{V}_A$ merger correlates with unread directions in $\mathcal{V}_A^\perp$ across tasks, and $S_{\perp\perp}$ is their conditional variance. Eliminating $\Delta W_\parallel^\star := \Delta W^\star Q_\parallel$ from the $2\times 2$ block normal equations of \eqref{eq:gram-obj} in basis $Q$ isolates $\Delta W_\perp^\star S_{\perp\perp} = R_\perp$, and completing the square in $\widehat{G}_\varepsilon$ gives \eqref{eq:floor} (full proof in \Cref{app:proofs}). In particular, when off-diagonal correlations are removed ($\alpha=0$), cross-subspace coupling collapses and routing fails, a control we test directly in \Cref{sec:mech-exp}.

\paragraph{Calibration shift during decoding.}
\label{sec:decode-shift}
Because \eqref{eq:gram-obj} depends on the calibration distribution, fitting on prompts alone incurs excess error whenever decoding activations shift: evaluating the decode-time objective $\mathcal{L}_{\mathrm{dec}}$ (with minimizer $\Delta W_{\mathrm{dec}}^\star$ and Cholesky factor $L_{\mathrm{dec}}$) at the prompt-fitted solution $\Delta W_{\mathrm{pre}}^\star$ adds $\mathcal{L}_{\mathrm{dec}}(\Delta W_{\mathrm{pre}}^\star)-\mathcal{L}_{\mathrm{dec}}(\Delta W_{\mathrm{dec}}^\star)=\|(\Delta W_{\mathrm{pre}}^\star-\Delta W_{\mathrm{dec}}^\star)\,L_{\mathrm{dec}}\|_F^2$, which is strictly positive whenever prompt and decode optima differ. In \Cref{sec:ood}, we find a large prompt-to-decode shift precisely in the MLP down-projection, where most of $\Delta W_\perp^\star$ concentrates, motivating the rollout calibration in \Cref{sec:method}.

\subsection{The SLR-Merge Algorithm}
\label{sec:method}

\Cref{alg:slr} summarizes \textsc{SLR-Merge}, which extends sequential \textsc{RegMean++} with three components motivated directly by Sections~\ref{sec:output-span}--\ref{sec:main-thm}: balanced solo-rollout calibration, factored solving inside $\mathcal{U}_B$, and post-propagation Cholesky-SVD compression.

\paragraph{Solo rollouts and balanced activation statistics.}
When prompt and generation statistics diverge, calibrating solely on prompt states incurs excess decoding risk. For each task $i$ and unlabeled prompt $p \in \mathcal{P}_i$, we therefore run solo adapter $i$ to greedily generate up to $L_{\mathrm{roll}}$ continuation tokens (stopping at the end-of-sequence token), without labels or output filtering, producing calibration sequences $\mathcal{S}_i$. Pooling all tokens uniformly would let long prompts dominate short answers; we instead accumulate prompt and decode second-moment matrices separately, normalized by their respective token counts, and weight them equally:
\begin{equation}
\label{eq:bal-gram}
G_i = \tfrac{1}{2}\bigl(G_i^{\mathrm{pre}} + G_i^{\mathrm{dec}}\bigr),
\end{equation}
where decode positions start at the final prompt token (which predicts the first generated token) and include all generated tokens. Applying \textsc{RegMean} off-diagonal damping then yields $\widehat{G}_i = \alpha G_i + (1-\alpha)\operatorname{diag}(G_i)$.

\paragraph{Sequential propagation and factored solve in $\mathcal{U}_B$.}
Following \textsc{RegMean++}, we fit Transformer blocks sequentially for $\ell = 1,\dots,N$. Before fitting block $\ell$, we run each sequence in $\mathcal{S}_i$ through the already-merged, uncompressed prefix blocks $1,\dots,\ell-1$ and collect activations at every adapted linear projection inside task $i$'s solo block $\ell$, accounting for layer-to-layer covariate shift. Updates remain uncompressed throughout the sequential pass so low-rank truncation error does not compound across depth. At each projection, \Cref{thm:output-span} guarantees $\Delta W^\star = U_B A_M^\star$: we compute the orthonormal output basis $U_B \in \mathbb{R}^{d_{\mathrm{out}}\times r_B}$ once via reduced QR (or rank-revealing thin SVD if rank-deficient), project the solo adapters to $\tilde{A}_i = U_B^\top B_i A_i$, and form $\widehat{G}_\varepsilon = \sum_i \widehat{G}_i + \varepsilon I = L L^\top$ in double precision with equal task weights ($w_i=1$) and ridge $\varepsilon$ scaled to $10^{-5}$ of the mean input variance (\Cref{app:details}). Solving $A_M^\star \widehat{G}_\varepsilon = \sum_i \tilde{A}_i \widehat{G}_i$ via triangular Cholesky back-substitution recovers the exact dense solution inside $\mathcal{U}_B$.

\paragraph{Post-propagation Cholesky-SVD compression.}
Once all blocks are fitted, each projection is compressed to the chosen target rank $r_M$. If $r_M \ge r_B$, the uncompressed factors $(U_B, A_M^\star)$ are returned directly. Otherwise, Step~4 reuses the existing Cholesky factor $L$ with no extra factorization: computing one thin SVD of the small $r_B \times d_{\mathrm{in}}$ matrix $A_M^\star L$ yields $\tilde{U}_{r_M}$ and the rank-$r_M$ LoRA factors $(U_B \tilde{U}_{r_M},\, \tilde{U}_{r_M}^\top A_M^\star)$, minimizing \eqref{eq:gram-obj} over rank-$r_M$ updates with $\|\Delta W^{(r_M)}\|_F \le \|\Delta W^\star\|_F$ (\Cref{thm:output-span}).

\paragraph{Complexity and serving footprint.}
Per projection, dense \textsc{RegMean++} solves a $d_{\mathrm{out}} \times d_{\mathrm{in}}$ system requiring $O(d_{\mathrm{out}} d_{\mathrm{in}}^2)$ back-substitution flops and $O(d_{\mathrm{out}} d_{\mathrm{in}} \min(d_{\mathrm{out}}, d_{\mathrm{in}}))$ flops for dense rank-$r_M$ SVD. Factoring through $U_B$ reduces right-hand-side accumulation and triangular back-substitution to $O(r_B d_{\mathrm{in}}^2)$ (a $d_{\mathrm{out}}/r_B$ speedup, up to $99\times$ on the widest MLP projections) and cuts compression SVD to $O(r_B^2 d_{\mathrm{in}})$, leaving only the shared $O(d_{\mathrm{in}}^3)$ Cholesky factorization unchanged. At inference, adapter storage drops from $O(K r (d_{\mathrm{out}} + d_{\mathrm{in}}))$ for $K$ separate LoRAs to constant $O(r_M (d_{\mathrm{out}} + d_{\mathrm{in}}))$ with zero routing overhead.

\begin{singlealg}
\ificml
\caption{\textsc{SLR-Merge}: label-free, gradient-free consolidation into one static LoRA without runtime routers.}
\label{alg:slr}
\fi
\centering
\small
\begin{tabular}{@{}>{\raggedright\arraybackslash}p{0.97\linewidth}@{}}
\toprule
\textsc{SLR-Merge} \quad ($N$-block model $W_0$, $K$ LoRAs $\{B_i A_i\}$, unlabeled prompts $\{\mathcal{P}_i\}$, $L_{\mathrm{roll}}, \alpha, \varepsilon, r_M$) \\
\midrule
1.\ \textbf{Output basis per projection.} Compute an orthonormal basis $U_B \in \mathbb{R}^{d_{\mathrm{out}} \times r_B}$ of $[B_1,\dots,B_K]$ by reduced QR (or rank-revealing SVD if rank-deficient), and set $\tilde{A}_i = U_B^\top B_i A_i$. \\
2.\ \textbf{Solo rollouts.} For each task $i$ and prompt $p \in \mathcal{P}_i$, greedily generate up to $L_{\mathrm{roll}}$ tokens with solo adapter $i$, stopping at the end-of-sequence (EOS) token, to form sequences $\mathcal{S}_i$. \\
3.\ \textbf{Sequential fit.} For blocks $\ell = 1,\dots,N$, run each $\mathcal{S}_i$ through the uncompressed merged blocks $1,\dots,\ell-1$ and feed the resulting states into task $i$'s solo block $\ell$: \\
\quad (a) At each adapted linear projection, form $G_i = \tfrac{1}{2}(G_i^{\mathrm{pre}} + G_i^{\mathrm{dec}})$ and damp it via $\widehat{G}_i = \alpha G_i + (1-\alpha)\operatorname{diag}(G_i)$. \\
\quad (b) With these inputs fixed, factor $\widehat{G}_\varepsilon = \sum_i \widehat{G}_i + \varepsilon I = L L^\top$, solve $A_M^\star \widehat{G}_\varepsilon = \sum_i \tilde{A}_i \widehat{G}_i$, set block $\ell$'s adapted weights to $W_0 + U_B A_M^\star$, and advance. \\
4.\ \textbf{Return factors per projection.} If $r_M \ge r_B$, return $(U_B, A_M^\star)$. Otherwise, take the leading $\min(r_M, \operatorname{rank}(A_M^\star L))$ left singular vectors $\tilde{U}_{r_M}$ of $A_M^\star L$ (\Cref{thm:output-span}) and return $(U_B \tilde{U}_{r_M},\, \tilde{U}_{r_M}^\top A_M^\star)$, or $0$ when $r_M=0$ or $r_B=0$. \\
\bottomrule
\end{tabular}
\ificml\else
\caption{\textsc{SLR-Merge}: label-free, gradient-free consolidation into one static LoRA without runtime routers.}
\label{alg:slr}
\fi
\end{singlealg}

\section{Experiments}
\label{sec:exp}

We evaluate single-LoRA merging across three models and twelve tasks, then test the routing mechanism directly.

\subsection{Experimental Setup}
\label{sec:setup}

\paragraph{Models and adapters.}
We evaluate on instruction-tuned Qwen2.5-3B (3B), Qwen2.5-7B (7B) \citep{qwen2024qwen}, and Llama-3.1-8B (Llama-8B) \citep{grattafiori2024llama}. On each model we train $K{=}12$ rank-16 solo LoRAs for 250 steps each across all seven linear projections per Transformer block (attention \texttt{q/k/v/o\_proj} and gated MLP \texttt{gate/up/down\_proj} using SwiGLU), raising mean task score by $45$--$48$ pp over the base model.

\paragraph{Tasks and metrics.}
The twelve tasks (\Cref{tab:tasks}) span intent and question classification, stance and emotion detection, arithmetic word problems (\texttt{numglue\_ds}), science and medical multiple choice, text-to-SQL, meeting summarization (\texttt{meetingbank}), and a synthetic closed-world recall task (\texttt{closed\_world\_qa}) that no base model can answer. Tasks are scored by exact match, multiple-choice accuracy, or ROUGE-L (\texttt{meetingbank}). \emph{All-12} is the unweighted mean test score, and \emph{Real-8} sets aside the four tasks on which every base model scores near zero (three many-way classification tasks and \texttt{closed\_world\_qa}). Out of distribution (OOD), we evaluate 200 \textsc{MMLU-Pro} \citep{wang2024mmlupro} and 120 \textsc{GSM8K} \citep{cobbe2021training} test prompts, neither seen during calibration.

\paragraph{Calibration and baselines.}
All task-calibrated Gram fits use the same 48 unlabeled training prompts per task; \textsc{SkillVec} \citep{sharma2026skillvec} uses 100 Alpaca \citep{taori2023alpaca} prompts per its protocol (\Cref{app:details}). \textsc{SLR-Merge} fixes $\alpha=0.98$, $L_{\mathrm{roll}}=24$, $w_i=1$, and the $10^{-5}$ ridge scaling across all models (we also evaluate unweighted plain SVD of $A_M^\star$), whereas baseline hyperparameters are selected on a held-out validation split. We compare against 25 static baseline methods (21 on 7B and Llama-8B, since four are 3B-only; \Cref{tab:full-baselines} also reports hyperparameter variants and mechanistic controls) and two $12\times$-storage dynamic routers (\textsc{Arrow} \citep{ostapenko2024arrow} and a 48-prompt last-token centroid router), 27 baselines in all. Prompt \textsc{RegMean++} shares our factored solver and damping, and Rollout \textsc{CrossMean} uses our exact balanced rollouts. Upper references are \emph{Solo Oracle} (selecting the matching solo adapter using ground-truth task identity) and supervised rank-16 Joint Multi-Task Learning (Joint MTL, trained jointly on all 12 tasks for 3,000 steps).

\subsection{Main Results}
\label{sec:main-results}

\begin{widefig}
\centering
\includegraphics[width=\ificml 0.85\linewidth\else\linewidth\fi]{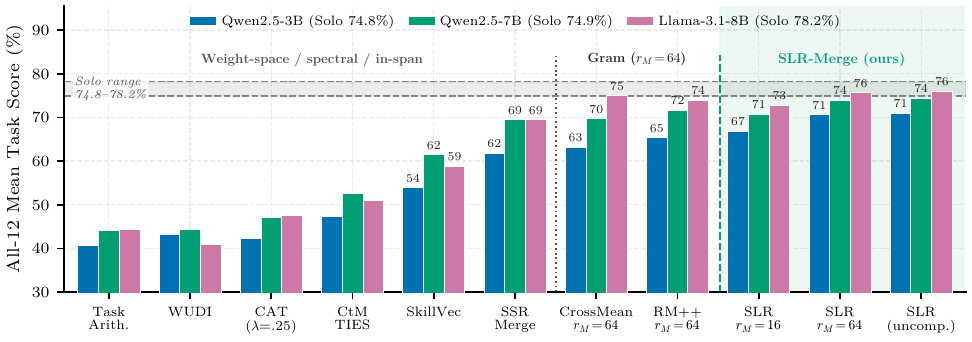}
\caption{Static merging of $K{=}12$ adapters across three LLMs (All-12 mean task score; dashed band = Solo Oracle). At $r_M{=}64$, \textsc{SLR-Merge} (shaded) beats every static baseline, including rank-matched Rollout \textsc{CrossMean} and Prompt \textsc{RegMean++} (RM++); at $r_M{=}16$, it beats every weight-space, spectral, and in-$\mathcal{V}_A$ baseline shown, as well as $r_M{=}16$ Prompt \textsc{RegMean++} (\Cref{tab:main,tab:full-baselines}).}
\label{fig:sota-static}
\end{widefig}

\begin{widefig}
\centering
\includegraphics[width=\ificml 0.83\linewidth\else\linewidth\fi]{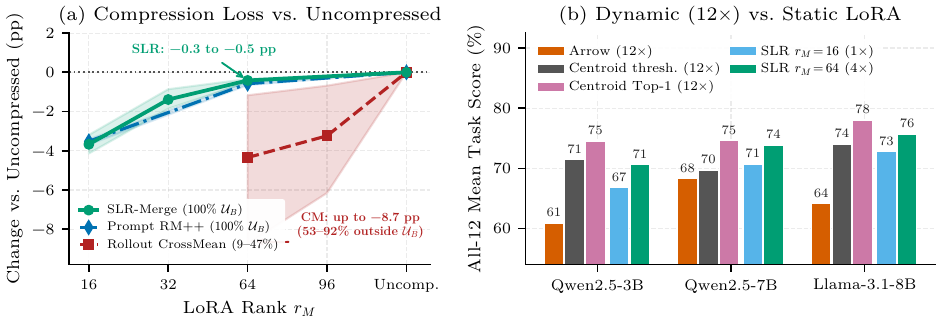}
\caption{\textbf{(a)} Score change vs.\ uncompressed merge as LoRA rank $r_M$ drops (three-LLM mean and range; Cholesky-SVD for \textsc{SLR-Merge} and Prompt \textsc{RegMean++}, plain SVD for Rollout \textsc{CrossMean}). \textsc{SLR-Merge} keeps $100\%$ of its squared Frobenius weight norm in $\mathcal{U}_B$, whereas Rollout \textsc{CrossMean} keeps $8.5$--$47.4\%$ and loses up to $8.7$ pp. \textbf{(b)} Dynamic $12\times$-storage routers vs.\ static \textsc{SLR-Merge}.}
\label{fig:comp-routers}
\end{widefig}

\paragraph{Static single-LoRA performance.}
At $r_M{=}64$ (one third of separate-adapter storage), \textsc{SLR-Merge} stays within $1.0$--$4.3$ pp of Solo Oracle and exceeds uncompressed prompt \textsc{RegMean++} on every model (\Cref{fig:sota-static,tab:main}). At $r_M{=}16$ (one twelfth of separate-adapter storage), it beats rank-matched prompt \textsc{RegMean++} by $1.7$--$4.5$ pp and every weight-space, spectral, and in-$\mathcal{V}_A$ baseline, including \textsc{SSR-Merge} \citep{wei2026ssrmerge} ($+1.2$--$5.1$ pp) and \textsc{SkillVec} ($+9.2$--$14.0$ pp). Alternative regimes that lead in specific settings are shown directly in \Cref{tab:main}: uncompressed prompt \textsc{RegMean++} exceeds $r_M{=}16$ \textsc{SLR-Merge} on 7B and Llama-8B; dense Rollout \textsc{CrossMean} edges out uncompressed \textsc{SLR-Merge} on 3B and Llama-8B while trailing on 7B; $12\times$-storage Centroid Top-1 stays within $0.4$ pp of Solo Oracle in domain; and supervised Joint MTL beats $r_M{=}16$ \textsc{SLR-Merge} by $3$--$5$ pp while collapsing \textsc{GSM8K}.

\paragraph{Rank-constrained compression.}
Because \textsc{SLR-Merge} keeps $100\%$ of its squared Frobenius weight norm inside $\mathcal{U}_B$, Cholesky-SVD to $r_M{=}64$ costs at most $0.51$ pp, whereas Rollout \textsc{CrossMean} places $52.6$--$91.5\%$ outside $\mathcal{U}_B$ and loses $1.2$--$8.7$ pp (\Cref{fig:comp-routers}a). Under matched plain SVD at $r_M{=}64$, \textsc{SLR-Merge} accordingly leads Rollout \textsc{CrossMean} on all three models by $0.8$--$7.2$ pp (\Cref{tab:main}). As guaranteed by \Cref{thm:output-span}, Cholesky-SVD lowers layerwise Gram truncation error by $1.27$--$1.69\times$ across every model and rank, yet downstream task scores remain close (Cholesky-SVD leads on 7B, while plain SVD edges ahead on 3B/Llama-8B and retains higher \textsc{GSM8K} at $r_M{=}16$).

\paragraph{Effect of rollout calibration.}
Balanced rollouts raise uncompressed All-12 over prompt \textsc{RegMean++} by $1.4$--$5.1$ pp, concentrated on the four near-zero-base tasks ($+5.3$--$15.5$ pp), while Real-8 stays within $0.5$ pp (\Cref{app:pertask}). \texttt{closed\_world\_qa} accounts for a large share ($1.6$ of $2.2$ pp on 7B), though excluding it still leaves $+0.6$--$2.7$ pp across all models. On \texttt{meetingbank}, 24-token rollouts cover only the summary opening and shift ROUGE-L by $-2.0$ to $+0.2$.

\paragraph{Comparison with dynamic routers and OOD behavior.}
At $r_M{=}16$, \textsc{SLR-Merge} beats data-free \textsc{Arrow} by $2.4$--$8.7$ pp at one twelfth of separate-adapter storage (\Cref{fig:comp-routers}b). Unthresholded Centroid Top-1 is stronger in domain, but routes $119$--$120$ of $120$ \textsc{GSM8K} prompts to \texttt{numglue\_ds}, collapsing \textsc{GSM8K} to $10.8$--$27.5\%$. Adding a per-task 5th-percentile fallback threshold restores \textsc{GSM8K}, but lowers in-domain All-12 below $r_M{=}64$ \textsc{SLR-Merge} on the two larger models ($69.7\%$ vs.\ $73.9\%$ on 7B; $74.0\%$ vs.\ $75.7\%$ on Llama-8B). Static \textsc{SLR-Merge} shares this arithmetic overlap, rising to $65.8$--$79.2\%$ \textsc{GSM8K} when \texttt{numglue\_ds} is omitted (\Cref{tab:main}), while \textsc{MMLU-Pro} for uncompressed \textsc{SLR-Merge} stays within $2.5$ pp of the base model (\Cref{tab:full-baselines}).

\paragraph{Stability and cost.}
Across three disjoint calibration draws, \textsc{SLR-Merge} varies by $\pm 0.08$--$0.45$ pp std.\ uncompressed ($\le 0.62$ pp at $r_M{=}16$), preserving the ordering against Rollout \textsc{CrossMean} (\Cref{tab:multiseed}). End-to-end merging takes $3.6$--$15.6$ min on one GPU; with GPU-resident factors on an NVIDIA L4, rank-64 Cholesky-SVD across all projections takes $1.85$--$2.24$ s, $136$--$1{,}232\times$ faster than dense SVD (\Cref{tab:speedup,app:details}).

\subsection{Mechanistic Verification and \texorpdfstring{$K$}{K}-Scaling}
\label{sec:mech-exp}

\begin{widefig}
\centering
\includegraphics[width=\ificml 0.77\linewidth\else\linewidth\fi]{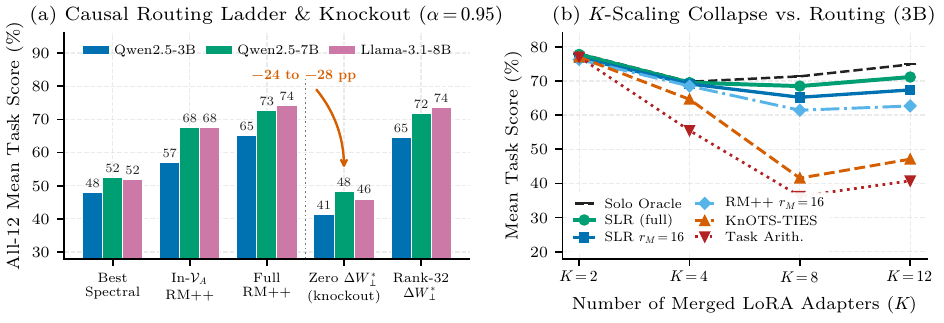}
\caption{\textbf{(a)} Causal ladder ($\alpha=0.95$, three LLMs): best spectral baseline, in-$\mathcal{V}_A$ refit, full prompt merge, $\Delta W_\perp^\star$ knockout ($-24$ to $-28$ pp), and rank-32 restoration. \textbf{(b)} Nested $K$-scaling on Qwen2.5-3B.}
\label{fig:schur}
\end{widefig}

To isolate the routing mechanism, we compare restricted and full prompt-Gram fits at $\alpha=0.95$ under a matched ridge (\Cref{tab:e1-control,fig:schur}). Across our three models with $K{=}12$ and $r{=}16$, the joint input span $\mathcal{V}_A$ covers at most $9.4\%$ of any projection's input dimensions, and only $1.0$--$1.7\%$ in \texttt{down\_proj}.

\paragraph{In-span refit, unread directions, and knockout.}
Refitting inside $\mathcal{V}_A$ already closes $53$--$75\%$ of the gap from the best spectral baseline to full prompt merging, confirming that in-span decorrelation matters (as in \textsc{SSR-Merge}). Letting the fit read $\mathcal{V}_A^\perp$ adds a further $5.1$--$8.1$ pp and reorganizes the update: over $94\%$ of squared weight energy moves into $\mathcal{V}_A^\perp$ ($47$--$79\%$ of it in \texttt{down\_proj}), while the in-span block norm $\|\Delta W^\star Q_\parallel\|_F$ shrinks by $40$--$59\%$. Zeroing $\Delta W_\perp^\star$ after fitting costs $23.9$--$28.2$ pp because the knockout freezes the smaller jointly fitted in-span block, whereas a restricted refit can readjust it; restoring rank 32 of $\Delta W_\perp^\star$ recovers $96$--$98\%$ of the drop.

\begin{figure}[ht]
  \centering
  \includegraphics[width=0.74\linewidth]{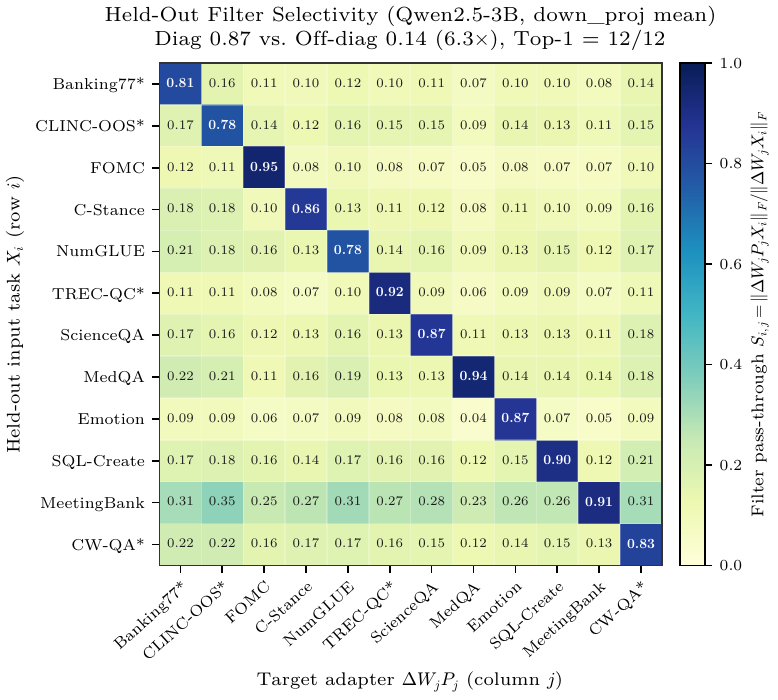}
  \caption{Direct $12 \times 12$ filter-selectivity matrix on 32 held-out test prompts per task (Qwen2.5-3B, balanced prompt-plus-decode activations from the uncompressed \textsc{SLR-Merge} model averaged over the five non-sink \texttt{down\_proj} layers $\{8, 14, 20, 26, 33\}$). Entry $(i,j)$ reports the output-norm ratio $S_{i,j} = \|\Delta W_j P_j X_i\|_F / \|\Delta W_j X_i\|_F$. Mean on-task norm preservation is $86.8\%$ versus $13.9\%$ off-task ($6.25\times$ ratio; $94.3\%$ vs.\ $12.8\%$, $7.37\times$ during decoding). The diagonal entry was largest in every row and every column of the averaged matrix.}
  \label{fig:selectivity}
\end{figure}

\paragraph{Held-out filter selectivity.}
On a held-out probe set of 32 prompts per task on 3B, let $X_i$ stack task $i$'s layer inputs. Across five middle-to-late \texttt{down\_proj} layers (excluding early layers with extreme activation outliers), the filtered-to-unfiltered output-norm ratio $\|\Delta W_j P_j X_i\|_F / \|\Delta W_j X_i\|_F$ averages $86.8\%$ on an adapter's own task and $13.9\%$ on other tasks, a $6.3\times$ selectivity that rises to $7.4\times$ during decoding (\Cref{fig:selectivity}). Without the filters, off-task output norms average $90.2\%$ of on-task ones.

\paragraph{Off-diagonal correlations and post-SwiGLU dimensionality.}
With pure diagonal Gram matrices ($\alpha=0$), only $7$--$10\%$ of squared weight energy enters $\mathcal{V}_A^\perp$, removing it costs at most $0.45$ pp, and All-12 falls $26.4$--$29.7$ pp below $\alpha=0.95$, confirming that routing relies on off-diagonal correlations (\Cref{tab:e1-control}). The concentration in \texttt{down\_proj} is not merely a width effect: even projected down to the model hidden width $d_{\mathrm{model}}$ via PCA or orthogonal projection, post-SwiGLU activations have $1.3$--$3.7\times$ the participation ratio $\mathrm{PR}(G):=(\operatorname{tr}G)^2/\operatorname{tr}(G^2)$ of \texttt{o\_proj} and pre-SwiGLU inputs (\Cref{tab:e1-control}), giving the filters more independent directions.

\paragraph{Scaling the number of adapters.}
On nested task subsets for 3B (\Cref{fig:schur}b), Task Arithmetic \citep{ilharco2022editing}, KnOTS-TIES \citep{stoica2024model}, and the Gram mergers stay within $2$ pp of Solo Oracle at $K{=}2$, whereas isotropic Core Space merging (Core-Iso-C; \citealp{panariello2025accurate}, \Cref{tab:kscaling}) already trails by $21.3$ pp. By $K{=}8$, Task Arithmetic and KnOTS-TIES fall to $36$--$42\%$ while $r_M{=}16$ \textsc{SLR-Merge} holds $65.2\%$; at $K{=}12$, $r_M{=}16$ trails Solo Oracle by $7.5$ pp using plain SVD in this sweep (matching the $7.6$--$8.0$ pp plain/Cholesky-SVD gap in \Cref{tab:main}) and uncompressed \textsc{SLR-Merge} by $3.8$ pp. Additional diagnostic probes (\Cref{app:probes}) confirm near-orthogonal adapter weights ($\cos \le 0.004$) despite $73$--$98\%$ off-task activation cross-firing, and rule out adapter output-norm inflation and LM-head competition as primary causes of collapse.

\subsection{Calibration and Ablations}
\label{sec:ood}

\begin{widefig}
\centering
\includegraphics[width=\ificml 0.77\linewidth\else\linewidth\fi]{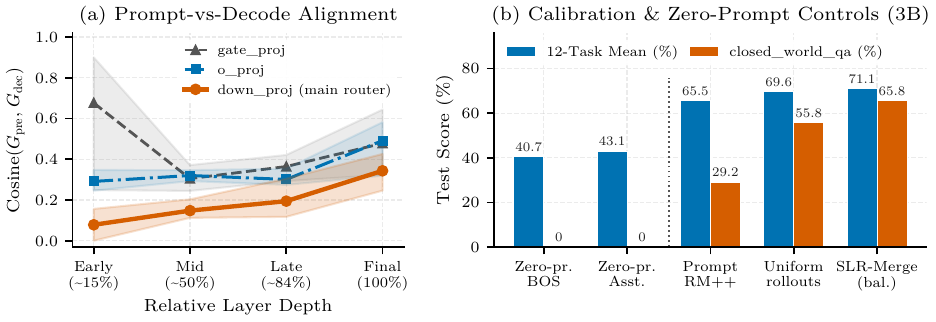}
\caption{\textbf{(a)} Held-out prompt-vs.-decode Gram cosine across depth (three-LLM mean and range), lowest in \texttt{down\_proj}. \textbf{(b)} Qwen2.5-3B calibration controls (All-12 and \texttt{closed\_world\_qa}): prompt-free rollouts from beginning-of-sequence (BOS) or assistant (Asst.) prefixes vs.\ prompt \textsc{RegMean++} (RM++), uniform rollouts, and balanced (bal.) \textsc{SLR-Merge}.}
\label{fig:ablation}
\end{widefig}

\paragraph{Prompt-to-decode activation shift.}
On held-out data, prompt (prefill) and decode Gram cosines are $0.0008$--$0.43$ in \texttt{down\_proj} versus $0.25$--$0.90$ in \texttt{o\_proj} and \texttt{gate\_proj} (\Cref{fig:ablation}a). On 3B decode tokens, \textsc{SLR-Merge} accordingly cuts relative squared adapter-output error by $28.5\%$ over prompt \textsc{RegMean++} ($34.9\%$ on \texttt{closed\_world\_qa}) while leaving prompt error nearly unchanged.

\paragraph{Prompts, balance, sensitivity, and anchoring.}
Prompt-free rollouts from a beginning-of-sequence (BOS) token or assistant prefix \citep{williams2025selfcalibration} score $40.7$--$43.1\%$ overall and $0.0\%$ on \texttt{closed\_world\_qa}, showing task prompts remain essential (\Cref{fig:ablation}b; \Cref{tab:ablation}). Balanced weighting beats uniform pooling on all three models ($+0.3$--$1.4$ pp on the primary draw; $+0.1$--$1.3$ pp across three draws). On 3B, cutting 48 prompts per task to 16 costs $2.7$ pp, whereas doubling to 96 adds $0.3$ pp; varying $L_{\mathrm{roll}}\in\{8,24,64\}$ or $\alpha\in[0.90,0.99]$ shifts All-12 by at most $0.41$ and $0.69$ pp (\Cref{tab:sens}). An optional Alpaca-rollout anchor ($\beta=4$) raises 3B \textsc{GSM8K} from $55.8\%$ to $79.2\%$ at a $2.0$ pp All-12 drop versus balanced \textsc{SLR-Merge} ($-1.3$ pp vs.\ its dense \texttt{float32} control), but fails on 7B ($19.2\%$ vs.\ $21.7\%$ \textsc{GSM8K}, $-2.2$ pp All-12), so we keep $\beta=0$ (\Cref{app:anchor}).

\section{Conclusion and Limitations}
\label{sec:discussion}

Multi-adapter serving is usually framed as a choice between weight-space merging, which degrades as tasks accumulate, and dynamic routing, which keeps every adapter in memory. We show that activation-space Gram merging operates through a third mechanism: a single static weight matrix can route implicitly across tasks by reading the input directions that solo adapters ignore, while writing strictly inside their shared output space. Turning this insight into \textsc{SLR-Merge}, via balanced rollout calibration and factored output-span compression, allows one static LoRA to closely approach separate per-task adapters and outperform data-free dynamic routing with constant storage and no runtime router.

The same linear-filter view marks the boundaries of static merging. Calibration still needs a small set of unlabeled task prompts and fixed-length rollouts can miss long-form generations, while our theory certifies layers individually rather than end-to-end compressed generation. More fundamentally, static linear filters select among tasks by activation similarity rather than composing multiple skills at full strength (\Cref{app:and-limit}), can fire on related out-of-distribution inputs, and require higher rank as the library grows. Addressing these limits via adaptive calibration, lightweight gating for simultaneous skill composition, or merge-aware adapter training remains open.

{\small
\setlength{\bibsep}{1.8pt}
\bibliographystyle{plainnat}
\bibliography{refs}
}

\clearpage
\appendix

\section{Proof of the Filter Decomposition}
\label{app:proofs}

\paragraph{Trace objective, block notation, and statistical reading.}
With damped Grams $\widehat{G}_i = \alpha G_i + (1-\alpha)\operatorname{diag}(G_i) \succeq 0$, the damped Gram objective with an optional zero-target off-domain anchor ($\beta \ge 0$, $\widehat{G}_0 \succeq 0$) takes the trace form
\[
  \mathcal{L}_{\mathbf{w},\alpha,\beta}(\Delta W)
  = \sum_{i=1}^K w_i \operatorname{tr}\!\big((\Delta W - \Delta W_i)\,\widehat{G}_i\,(\Delta W - \Delta W_i)^\top\big)
  + \beta \operatorname{tr}\!\big(\Delta W \widehat{G}_0 \Delta W^\top\big)
  + \varepsilon\,\|\Delta W\|_F^2,
\]
where $\widehat{G} := \sum_{i=1}^K w_i \widehat{G}_i + \beta \widehat{G}_0$ and $\widehat{G}_\varepsilon := \widehat{G} + \varepsilon I \succ 0$.
This generalizes \eqref{eq:gram-obj} with explicit subscripts and an optional off-domain anchor; setting $\beta = 0$ defines $\mathcal{L}_{\mathbf{w},\alpha} := \mathcal{L}_{\mathbf{w},\alpha,0}$ (which matches \eqref{eq:gram-obj}), and $\alpha = 1, \beta = 0$ recovers the undamped ridge-regression expectation.
Scaling all $w_i$, $\beta$, and the absolute ridge $\varepsilon$ by the same $c > 0$ preserves every $P_i$ and $\Delta W^\star$ (so Algorithm~1's $w_i = 1$ matches $w_i = 1/K$ under proportional ridge scaling).
For $r_B \ge 1$ ($r_B = 0 \implies \Delta W^\star = 0$), let $U_B \in \mathbb{R}^{d_{\mathrm{out}} \times r_B}$ be an orthonormal basis of $\mathcal{U}_B$, and define $\tilde{A}_i := U_B^\top \Delta W_i \in \mathbb{R}^{r_B \times d_{\mathrm{in}}}$, $R_B := \sum_{i=1}^K w_i \tilde{A}_i \widehat{G}_i$, and $Z^\star := A_M^\star L = (L^{-1} R_B^\top)^\top$, where $\widehat{G}_\varepsilon = L L^\top$.
For $1 \le r_A < d_{\mathrm{in}}$, choose an orthonormal basis $Q = [Q_\parallel, Q_\perp]$ aligned with $\mathcal{V}_A \oplus \mathcal{V}_A^\perp$, with orthogonal projector $\Pi_\perp := Q_\perp Q_\perp^\top$, so $\Delta W_i Q = [\Delta W_{i,\parallel}, 0]$, $\Delta W^\star Q = [\Delta W_\parallel^\star, \Delta W_\perp^\star]$,
\[
  Q^\top \widehat{G}_i Q = \begin{pmatrix} G_{i,\parallel\parallel} & G_{i,\parallel\perp} \\ G_{i,\perp\parallel} & G_{i,\perp\perp} \end{pmatrix},
  \qquad
  Q^\top \widehat{G}_\varepsilon Q = \begin{pmatrix} G_{\parallel\parallel} & G_{\parallel\perp} \\ G_{\perp\parallel} & G_{\perp\perp} \end{pmatrix},
\]
with Schur complement $S_{\perp\perp} := G_{\perp\perp} - G_{\perp\parallel} G_{\parallel\parallel}^{-1} G_{\parallel\perp} \succ 0$ and cross-subspace coupling $G_{i,\parallel\perp} = \alpha Q_\parallel^\top G_i Q_\perp + (1-\alpha) Q_\parallel^\top \operatorname{diag}(G_i) Q_\perp$.
Let $\Delta W_{\mathcal{V}_A}^\star = [\Delta W_{\parallel,\mathrm{con}}^\star, 0]Q^\top$ minimize $\mathcal{L}_{\mathbf{w},\alpha,\beta}$ over $\{\Delta W : \Delta W Q_\perp = 0\}$, where $\Delta W_{\parallel,\mathrm{con}}^\star = (\sum_{i=1}^K w_i \Delta W_{i,\parallel} G_{i,\parallel\parallel}) G_{\parallel\parallel}^{-1}$, and define the cross-subspace residual $R_\perp := \sum_{i=1}^K w_i (\Delta W_{i,\parallel} - \Delta W_{\parallel,\mathrm{con}}^\star) G_{i,\parallel\perp} - \beta \Delta W_{\parallel,\mathrm{con}}^\star G_{0,\parallel\perp}$.

For $\alpha = 1$, $\beta = 0$, and $\Pr(T = i) = w_i$ ($\sum_i w_i = 1$), let $y = x + \eta$, where $\eta$ is independent of $(T, x)$, has mean zero, and has covariance $\varepsilon I$.
The uncentered cross-moment of $\mathbf{1}[T = i]\,x$ and $y$ is $w_i G_i$, and $\mathbb{E}[yy^\top] = \widehat{G}_\varepsilon$, so $P_i y$ is the exact homogeneous LMMSE estimate of $\mathbf{1}[T = i]\,x$ from $y$.
With clean inputs ($\varepsilon = 0$), the minimum-Frobenius-norm pseudoinverse solution uses $w_i G_i (\sum_j w_j G_j)^+$ and still satisfies $\operatorname{col}(\Delta W^\star) \subseteq \mathcal{U}_B$.
If the nonzero ranges $S_i = \operatorname{range}(G_i)$ form a direct sum $S = \bigoplus_{i=1}^K S_i$ and each has positive weight $w_i > 0$, then as $\varepsilon \downarrow 0$, $P_i$ tends to the oblique projector onto $S_i$ along $\bigoplus_{j \neq i} S_j$ (vanishing on $S^\perp$), recovering $\Delta W^\star x = \Delta W_i x$ on every $S_i$.

\begin{proof}[Proof of \Cref{thm:output-span,thm:routing} (including $\beta \ge 0$)]
Since $G_i \succeq 0 \implies \operatorname{diag}(G_i) \succeq 0$, we have $\widehat{G}_i \succeq 0$ for all $\alpha \in [0, 1]$ and $\widehat{G}_\varepsilon \succeq \varepsilon I \succ 0$.
Expanding $\mathcal{L}_{\mathbf{w},\alpha,\beta}(\Delta W^\star + E)$ around any solution of $\Delta W^\star \widehat{G}_\varepsilon = \sum_{i=1}^K w_i \Delta W_i \widehat{G}_i$ cancels the linear cross-term by symmetry of $\widehat{G}_i, \widehat{G}_0, \widehat{G}_\varepsilon$, giving the completing-the-square identity
\begin{equation}
  \mathcal{L}_{\mathbf{w},\alpha,\beta}(\Delta W) - \mathcal{L}_{\mathbf{w},\alpha,\beta}(\Delta W^\star)
  = \operatorname{tr}\!\big(E \widehat{G}_\varepsilon E^\top\big)
  = \|E L\|_F^2,
  \qquad E := \Delta W - \Delta W^\star,
  \label{eq:app-square}
\end{equation}
where $\widehat{G}_\varepsilon = L L^\top$ is the Cholesky factorization.
Invertibility of $\widehat{G}_\varepsilon$ establishes uniqueness of $\Delta W^\star = (\sum_{i=1}^K w_i \Delta W_i \widehat{G}_i)\widehat{G}_\varepsilon^{-1} = \sum_{i=1}^K \Delta W_i P_i$.

\emph{Proof of \Cref{thm:output-span}.}
Because $\Delta W_i = U_B \tilde{A}_i$, we have $\Delta W^\star = U_B \sum_{i=1}^K \tilde{A}_i P_i = U_B A_M^\star$.
Complete $U_B$ to an orthogonal matrix $[U_B, U_B^\perp] \in \mathbb{R}^{d_{\mathrm{out}} \times d_{\mathrm{out}}}$ and decompose any $\Delta W = U_B A_M + U_B^\perp A_\perp$.
By \eqref{eq:app-square} and column orthogonality ($U_B^\top U_B = I_{r_B}$, $U_B^\top U_B^\perp = 0$),
\[
  \mathcal{L}_{\mathbf{w},\alpha,\beta}(\Delta W) - \mathcal{L}_{\mathbf{w},\alpha,\beta}(\Delta W^\star)
  = \|(A_M - A_M^\star)L\|_F^2 + \|A_\perp L\|_F^2.
\]
If $\operatorname{rank}(\Delta W) \le r_M$, then $\operatorname{rank}(A_M) = \operatorname{rank}(U_B^\top \Delta W) \le r_M$.
Because $L$ is invertible, zeroing $A_\perp$ strictly lowers loss whenever $A_\perp \neq 0$ without increasing rank, so every minimizer under $\operatorname{rank}(\Delta W) \le r_M$ has $A_\perp = 0$, i.e., $\operatorname{col}(\Delta W) \subseteq \mathcal{U}_B$ (for $r_M=0$ or $r_B=0$, the minimizer is $0$).
Since $A_M \mapsto Z = A_M L$ is a rank-preserving bijection, writing the thin SVD $Z^\star = \tilde{U}\Sigma\tilde{V}^\top$ with leading $\tilde{r} = \min(r_M, \operatorname{rank}(Z^\star))$ triplets $(\tilde{U}_{\tilde{r}}, \Sigma_{\tilde{r}}, \tilde{V}_{\tilde{r}})$, Eckart--Young--Mirsky minimizes $\|Z - Z^\star\|_F^2$ over $\operatorname{rank}(Z) \le r_M$ at $Z_{\tilde{r}} = \tilde{U}_{\tilde{r}} \Sigma_{\tilde{r}} \tilde{V}_{\tilde{r}}^\top = \tilde{U}_{\tilde{r}} \tilde{U}_{\tilde{r}}^\top Z^\star$ with exact excess loss $\sum_{j > r_M} \sigma_j^2(Z^\star)$, where $Z^\star = R_B \widehat{G}_\varepsilon^{-1} L = R_B L^{-\top} = (L^{-1} R_B^\top)^\top$.
Right-multiplying by $L^{-1}$ gives $A_M^{\mathrm{opt}} = Z_{\tilde{r}} L^{-1} = \tilde{U}_{\tilde{r}} \widehat{A}_{\tilde{r}}$ with $\widehat{A}_{\tilde{r}} = \Sigma_{\tilde{r}} \tilde{V}_{\tilde{r}}^\top L^{-1} = \tilde{U}_{\tilde{r}}^\top Z^\star L^{-1} = \tilde{U}_{\tilde{r}}^\top A_M^\star$.
Finally, because $U_B \tilde{U}_{\tilde{r}}$ and $U_B$ have orthonormal columns and $\tilde{U}_{\tilde{r}} \tilde{U}_{\tilde{r}}^\top$ is an orthogonal projector,
\[
  \|\Delta W^{(r_M)}\|_F
  = \|\widehat{A}_{\tilde{r}}\|_F
  = \|\tilde{U}_{\tilde{r}} \tilde{U}_{\tilde{r}}^\top A_M^\star\|_F
  \le \|A_M^\star\|_F
  = \|\Delta W^\star\|_F.
\]
(Unweighted thin SVD $A_M^\star \approx A_M^{(r_M)}$ instead minimizes Frobenius error $\|\Delta W - \Delta W^\star\|_F$ with excess objective loss bounded by $\lambda_{\max}(\widehat{G}_\varepsilon)\sum_{j > r_M} \sigma_j^2(A_M^\star)$.)

\emph{Proof of \Cref{thm:routing}.}
Right-multiplying $\Delta W^\star = \sum_{i=1}^K \Delta W_i P_i$ by $Q = [Q_\parallel, Q_\perp]$ yields the orthogonal block $\Delta W_\perp^\star = \sum_{i=1}^K \Delta W_{i,\parallel} (P_i)_{\parallel\perp}$.
Right-multiplying $\Delta W^\star \widehat{G}_\varepsilon = \sum_{i=1}^K w_i \Delta W_i \widehat{G}_i$ by $Q$ yields the $\parallel$ and $\perp$ block equations:
\begin{align*}
  \Delta W_\parallel^\star G_{\parallel\parallel} + \Delta W_\perp^\star G_{\perp\parallel} &= \sum_{i=1}^K w_i \Delta W_{i,\parallel} G_{i,\parallel\parallel}, \\
  \Delta W_\parallel^\star G_{\parallel\perp} + \Delta W_\perp^\star G_{\perp\perp} &= \sum_{i=1}^K w_i \Delta W_{i,\parallel} G_{i,\parallel\perp}.
\end{align*}
Because $Q_\parallel^\top (\varepsilon I) Q_\perp = 0$, we have $G_{\parallel\perp} = \sum_{i=1}^K w_i G_{i,\parallel\perp} + \beta G_{0,\parallel\perp}$.
Solving the second equation for $\Delta W_\perp^\star$ ($G_{\perp\perp} \succeq \varepsilon I \succ 0$) gives
\[
  \Delta W_\perp^\star
  = \left(\sum_{i=1}^K w_i (\Delta W_{i,\parallel} - \Delta W_\parallel^\star)\, G_{i,\parallel\perp} - \beta\,\Delta W_\parallel^\star\, G_{0,\parallel\perp}\right) G_{\perp\perp}^{-1},
\]
which also equals $\sum_{i=1}^K \Delta W_{i,\parallel}(P_i)_{\parallel\perp}$.
Minimizing $\mathcal{L}_{\mathbf{w},\alpha,\beta}([\Delta W_\parallel, 0]Q^\top)$ yields $\Delta W_{\parallel,\mathrm{con}}^\star G_{\parallel\parallel} = \sum_{i=1}^K w_i \Delta W_{i,\parallel} G_{i,\parallel\parallel}$, so $E_\parallel := \Delta W_{\parallel,\mathrm{con}}^\star - \Delta W_\parallel^\star = \Delta W_\perp^\star G_{\perp\parallel} G_{\parallel\parallel}^{-1}$.
Substituting $\Delta W_\parallel^\star = \Delta W_{\parallel,\mathrm{con}}^\star - \Delta W_\perp^\star G_{\perp\parallel} G_{\parallel\parallel}^{-1}$ into the $\perp$ block equation gives $\Delta W_\perp^\star S_{\perp\perp} = R_\perp$, hence $\Delta W_\perp^\star = R_\perp S_{\perp\perp}^{-1}$ ($S_{\perp\perp} \succeq \varepsilon I \succ 0$), establishing \eqref{eq:schur-perp}.
For $E = \Delta W_{\mathcal{V}_A}^\star - \Delta W^\star = [E_\parallel, -\Delta W_\perp^\star]Q^\top$, we obtain $(EQ)(Q^\top \widehat{G}_\varepsilon Q) = [0,\, -\Delta W_\perp^\star S_{\perp\perp}]$, so \eqref{eq:app-square} yields
\[
  \mathcal{L}_{\mathbf{w},\alpha,\beta}(\Delta W_{\mathcal{V}_A}^\star) - \mathcal{L}_{\mathbf{w},\alpha,\beta}(\Delta W^\star)
  = \operatorname{tr}\!\big(\Delta W_\perp^\star S_{\perp\perp} (\Delta W_\perp^\star)^\top\big)
  = \operatorname{tr}\!\big(R_\perp S_{\perp\perp}^{-1} R_\perp^\top\big) \ge 0,
\]
zero if and only if $R_\perp = 0$.
\end{proof}

\subsection{Boundary on Simultaneous Skill Composition}
\label{app:and-limit}

While \Cref{thm:routing} explains how static Gram merging routes separate tasks (\textsc{OR}), the same linear filters $P_i = w_i \widehat{G}_i \widehat{G}_\varepsilon^{-1}$ limit simultaneous multi-skill activation (\textsc{AND}), accounting for the trade-off reported by \citet{tam2024realistic}.

\begin{proposition}[Partition-of-unity limit]
\label{prop:and-limit}
Under the assumptions of \Cref{thm:output-span,thm:routing} ($\beta=0$), each $P_i$ is similar to the symmetric whitened filter $\widetilde{P}_i := \widehat{G}_\varepsilon^{-1/2}(w_i \widehat{G}_i)\widehat{G}_\varepsilon^{-1/2}$ obeying $0 \preceq \widetilde{P}_i \prec I$, so $\operatorname{spec}(P_i) \subset [0,1)$.
Their sum is symmetric and obeys
\begin{equation}
  0 \preceq \sum_{i=1}^K P_i = I - \varepsilon \widehat{G}_\varepsilon^{-1} \prec I.
  \label{eq:pou}
\end{equation}
Consequently, for every nonzero $x \in \mathbb{R}^{d_{\mathrm{in}}}$ and any $w_i \ge 0$,
\begin{equation}
  \sum_{i=1}^K \|x - P_i x\|_2 > (K - 1)\|x\|_2,
  \qquad
  \sum_{i=1}^K \gamma_i(x) < 1,
  \quad
  \gamma_i(x) := \frac{x^\top \widehat{G}_\varepsilon^{-1}(w_i \widehat{G}_i)\widehat{G}_\varepsilon^{-1} x}{x^\top \widehat{G}_\varepsilon^{-1} x} \in [0, 1).
  \label{eq:and-imposs}
\end{equation}
For $K=2$ skills $(A, B)$ with $w_A, w_B > 0$, static merging limits how closely both filters can pass the same full input: on equal Grams ($\widehat{G}_A = \widehat{G}_B$, $w_A = w_B$), $P_A = P_B = \frac{1}{2}(I - \varepsilon\widehat{G}_\varepsilon^{-1})$; on unequal Grams ($\widehat{G}_A \neq \widehat{G}_B$), $\|P_A x\|_{\widehat{G}_\varepsilon^{-1}} < \sqrt{1 - \gamma_B(x)}\,\|x\|_{\widehat{G}_\varepsilon^{-1}}$, so $\gamma_B(x) \to 1$ implies $\|P_A x\|_{\widehat{G}_\varepsilon^{-1}} / \|x\|_{\widehat{G}_\varepsilon^{-1}} \to 0$.
\end{proposition}

\begin{proof}
For $\beta = 0$, clearly $\widetilde{P}_i = \widetilde{P}_i^\top \succeq 0$, and $I - \widetilde{P}_i = \widehat{G}_\varepsilon^{-1/2}(\sum_{j \neq i} w_j \widehat{G}_j + \varepsilon I)\widehat{G}_\varepsilon^{-1/2} \succeq \varepsilon \widehat{G}_\varepsilon^{-1} \succ 0$, so $0 \preceq \widetilde{P}_i \prec I$.
Since $P_i = \widehat{G}_\varepsilon^{1/2} \widetilde{P}_i \widehat{G}_\varepsilon^{-1/2}$, each $P_i$ is $\mathbb{R}$-diagonalizable with $\operatorname{spec}(P_i) \subset [0, 1)$.
Summing gives $\sum_{i=1}^K P_i = (\widehat{G}_\varepsilon - \varepsilon I)\widehat{G}_\varepsilon^{-1} = I - \varepsilon \widehat{G}_\varepsilon^{-1}$, which is symmetric with $0 \preceq I - \varepsilon \widehat{G}_\varepsilon^{-1} \prec I$ (with $\beta > 0$, $\sum_i P_i = I - (\beta \widehat{G}_0 + \varepsilon I)\widehat{G}_\varepsilon^{-1}$ remains strictly contractive in the $\widehat{G}_\varepsilon^{-1/2}$-whitened norm).
For any $x \neq 0$, the triangle inequality and $(K-1)I + \varepsilon \widehat{G}_\varepsilon^{-1} \succ (K-1)I$ yield
\[
  \sum_{i=1}^K \|x - P_i x\|_2
  \ge \left\|Kx - \sum_{i=1}^K P_i x\right\|_2
  = \left\|\big((K-1)I + \varepsilon \widehat{G}_\varepsilon^{-1}\big)x\right\|_2
  > (K-1)\|x\|_2.
\]
Setting $z := \widehat{G}_\varepsilon^{-1/2} x \neq 0$ gives $\gamma_i(x) = z^\top \widetilde{P}_i z / \|z\|_2^2 \in [0, 1)$ and $\sum_{i=1}^K \gamma_i(x) < 1$.
For $K=2$: (a)~when $\widehat{G}_A = \widehat{G}_B$ and $w_A = w_B$, $P_A = P_B = \frac{1}{2}(I - \varepsilon \widehat{G}_\varepsilon^{-1})$, and whenever $\widehat{G}_A \succ 0$ is invertible (or $\mathcal{V}_A \subseteq \operatorname{range}(\widehat{G}_A)$), $\Delta W_\perp^\star = O(\varepsilon) \to 0$ as $\varepsilon \to 0^+$;
(b)~$P_A x = (x - P_B x) - \varepsilon \widehat{G}_\varepsilon^{-1} x$, and $\widetilde{P}_A^2 \preceq \widetilde{P}_A \implies \|P_A x\|_{\widehat{G}_\varepsilon^{-1}}^2 = \|\widetilde{P}_A z\|_2^2 \le z^\top \widetilde{P}_A z < (1 - \gamma_B(x))\|x\|_{\widehat{G}_\varepsilon^{-1}}^2$.
If $\widehat{G}_A \widehat{G}_B = 0$, then $\widehat{G}_\varepsilon$ maps $\operatorname{range}(\widehat{G}_B) \subseteq \ker(\widehat{G}_A)$ onto itself, so $\widehat{G}_\varepsilon^{-1}$ does too; hence $x \in \operatorname{range}(\widehat{G}_B) \implies P_A x = 0$.
\end{proof}

\paragraph{Controlled two-skill verification.}
To test \Cref{prop:and-limit}, we trained two Qwen2.5-3B LoRAs on disjoint domains, Spanish XML tagging ($A$, $99.2\%$ solo format compliance) and synthetic recall ($B$, $90.0\%$ solo exact match), and evaluated zero-pair combined prompts requiring $B$'s correct answer in $A$'s format (defining joint success as both correct answer and required format).
Plain weight addition ($\Delta W_A + \Delta W_B$) scored $50.0\%$ joint success, whereas \textsc{SLR-Merge} scored $20.0\%$ (prompt \textsc{RegMean++}: $23.3\%$) while preserving $99.2\%$ format compliance on pure-$A$ prompts.
On a second recorded pair (JSON formatting plus arithmetic), both weight addition and \textsc{SLR-Merge} scored $0.0\%$ joint success (neither experiment directly measured $\gamma_i(x)$).

\paragraph{Why \textup{\textsc{CrossMean}} can leave $\mathcal{U}_B$.}
\textsc{CrossMean} \citep{eliasof2026crossmean} uses normalized cross-Grams $M_i = \bar{X}_i^\top \Lambda_i \tilde{X}_i / t_i$ ($t_i = \operatorname{tr}(\Lambda_i) > 0$) and merged-prefix Grams $\tilde{G}_i = \tilde{X}_i^\top \Lambda_i \tilde{X}_i / t_i$, where $X_i(s) \in \mathbb{R}^{n_i \times d_{\mathrm{in}}}$ stacks calibration inputs at interpolation weights $s \in S = \{0, \tfrac{1}{2}, 1\}$, $\Lambda_i$ are nonnegative token weights, $\tilde{X}_i = X_i(0)$, and $\bar{X}_i = \frac{1}{|S|}\sum_{s \in S} X_i(s)$.
Applying the same linear off-diagonal damping to both statistics ($\widehat{M}_i, \widehat{\tilde{G}}_i$) and setting $D := \sum_{i=1}^K (\widehat{M}_i - \widehat{\tilde{G}}_i)$ and $\Pi_B := U_B U_B^\top$, ridge on the update $\Delta W_M$ gives
\[
  \Delta W_M \!\left(\sum_{i=1}^K \widehat{\tilde{G}}_i + \varepsilon I\right)
  = \sum_{i=1}^K \Delta W_i \widehat{M}_i + W_0 D
\]
(ridge on full $W$ adds $-\varepsilon W_0$ to the right-hand side).
Because the left-hand Gram is invertible and $(I - \Pi_B)\Delta W_i = 0$, $\operatorname{col}(\Delta W_M) \nsubseteq \mathcal{U}_B$ holds if and only if $(I - \Pi_B) W_0 D \neq 0$.
In that case, the Gram merger's rank-$r_B$ guarantee no longer applies.

\section{Experimental Details and Additional Results}
\label{app:tables}

\subsection{Protocol, Baselines, Stability, and Efficiency}
\label{app:details}

Backbone depths and MLP intermediate widths $d_{\mathrm{ff}}$ are 36 layers ($d_{\mathrm{ff}}=11{,}008$) for Qwen2.5-3B, 28 layers ($d_{\mathrm{ff}}=18{,}944$) for Qwen2.5-7B, and 32 layers ($d_{\mathrm{ff}}=14{,}336$) for Llama-3.1-8B.
Each solo LoRA uses $r=16$, $\alpha_{\mathrm{LoRA}}=32$ on all seven linear projections (\texttt{q,k,v,o,gate,up,down\_proj}) (in \Cref{sec:theory}, the constant scaling factor $\alpha_{\mathrm{LoRA}}/r$ is absorbed into $B_i$), trained for $250$ steps ($400$ for \texttt{closed\_world\_qa}) on up to $1{,}600 / 120 / 200$ train/dev/test items per task; Balanced Joint MTL trains for $3{,}000$ steps ($r=16$ on all backbones, plus $r=64$ on 3B).
General retention evaluates 200 \textsc{MMLU-Pro} items and 120 \textsc{GSM8K} items (512-token generation).
Three-seed stability (\Cref{tab:multiseed}) uses disjoint draws \texttt{train[0:48]}, \texttt{[48:96]}, and \texttt{[96:144]}.
\textsc{SLR-Merge} uses $w_i = 1$ ($\beta = 0$) and builds $U_B$ via reduced QR (full column rank $r_B = Kr$ across our $K=12$ adapters; rank-revealing thin SVD dropping singular values $< 10^{-8}\sigma_1$ in the general rank-deficient case).
Grams are accumulated in \texttt{float32} on GPU with ridge $\varepsilon = \max(10^{-8}, 10^{-5}\operatorname{tr}(\sum_i \widehat{G}_i)/d_{\mathrm{in}})$ (with added diagonal jitter on Cholesky failure), and solved via Cholesky in \texttt{float64} on CPU (the $1.5$--$3.7\times 10^{-4}$ relative difference against dense reference in \Cref{tab:speedup} reflects \texttt{float32} RHS accumulation rather than algebraic discrepancy).
For Cholesky-SVD fold-back, $Z^\star = A_M^\star L$ is factored in \texttt{float32} on GPU (copying CPU \texttt{float64} $L$ to GPU adds host-to-device transfer cost: $36.3 / 83.4 / 66.5$ s total across all layers on 3B/7B/Llama-8B, still $6.9\times$--$40.2\times$ faster than estimated dense SVD, while GPU-resident \texttt{float64} takes $24.8 / 27.6 / 28.0$ s); unit-scale LoRA export sets \texttt{lora\_alpha} to the stored positive rank $\tilde{r}$, while benchmark evaluation materializes the factored product in \texttt{float16} (unweighted SVD of $A_M^\star$ provides the plain-SVD baseline).
Sequences use head-plus-tail truncation at $352$ tokens (preserving the assistant prefix), stop at any model-configured EOS token, and assign the final prompt token (predicting the first answer token) to the decode group $G_i^{\mathrm{dec}}$.
Faithful \textsc{CrossMean} uses $S=\{0,\tfrac{1}{2},1\}$, \texttt{float64} CPU Cholesky, and $\varepsilon=10^{-4}\operatorname{tr}(\widehat{G})/d_{\mathrm{in}}$.
Centroid Routing uses \texttt{dev}-selected last-token base-model pooling over the same \texttt{train[:48]} prompts; \textsc{Arrow} tunes top-$k$ and temperature on \texttt{dev}.
For recent LoRA baselines, \textsc{CAT Merging} trims the top $c=3$ conflict directions per layer, \textsc{SkillVec} uses 100 Alpaca prompts to identify $9$--$10$ structural Base slots (dimension $7$--$11$, covering $17\%$ of tokens), and \textsc{SSR-Merge} solves constrained in-$\mathcal{V}_A$ OLS at $\alpha=1.0$.
Data-free \textsc{WUDI-CFS} tunes its conflict scaling on \texttt{dev}, \textsc{CtM-TIES} compresses per-task LoRAs before TIES merging into one rank-$r_M$ LoRA ($r_M\in\{16,64\}$), and the diagonal-Gram baseline solves a parallel diagonal ridge problem on solo inputs lifted into $\mathcal{U}_B$ (uncompressed, rank $\le r_B$).

\begin{table}[ht]
\centering
\caption{Three-draw disjoint calibration stability (mean $\pm$ std of All-12 score \%; compressed \textsc{SLR-Merge} rows use $\mathcal{U}_B$-factored plain SVD). Bold marks the highest score per serving regime.}
\label{tab:multiseed}
\begin{tabular}{@{}lrrr@{}}
\toprule
\textbf{Method (3 Disjoint Calibration Draws)} & \textbf{Qwen2.5-3B} & \textbf{Qwen2.5-7B} & \textbf{Llama-3.1-8B} \\
\midrule
\multicolumn{4}{@{}l}{\emph{Dense non-$\mathcal{U}_B$ (\texttt{dev}-tuned $\alpha$, non-LoRA-compressible):}} \\
\textsc{CrossMean} (prompt, \texttt{dev}-best $\alpha$) & $66.06 \pm 0.53$ & $69.21 \pm 0.55$ & $74.51 \pm 0.18$ \\
Rollout \textsc{CrossMean} (dense) & $\mathbf{71.77 \pm 0.39}$ & $\mathbf{72.23 \pm 0.53}$ & $\mathbf{75.82 \pm 0.44}$ \\
\midrule
\multicolumn{4}{@{}l}{\emph{$\mathcal{U}_B$-invariant LoRA-native (fixed $\alpha=0.98$, single-LoRA compressible):}} \\
\textsc{RegMean++} (prompt, $\mathcal{U}_B$-factored) & $65.71 \pm 0.25$ & $72.10 \pm 0.39$ & $73.95 \pm 0.26$ \\
Uniform Rollouts (full) & $69.34 \pm 0.35$ & $73.62 \pm 0.21$ & $75.28 \pm 0.42$ \\
\textsc{SLR-Merge} (full, $\mathcal{U}_B$-invariant) & $\mathbf{70.67 \pm 0.45}$ & $\mathbf{73.76 \pm 0.08}$ & $\mathbf{75.54 \pm 0.28}$ \\
\quad $\hookrightarrow$ \textsc{SLR-Merge} LoRA $r_M=64$ (Plain SVD) & $70.20 \pm 0.27$ & $72.97 \pm 0.39$ & $75.34 \pm 0.33$ \\
\quad $\hookrightarrow$ \textsc{SLR-Merge} LoRA $r_M=16$ (Plain SVD) & $67.20 \pm 0.17$ & $70.39 \pm 0.11$ & $72.66 \pm 0.62$ \\
\bottomrule
\end{tabular}

\vspace{2pt}
\parbox{\linewidth}{\centering\scriptsize Prompt \textsc{CrossMean} uses $\alpha=0.90/0.35/0.90$ across all 3 draws; Rollout \textsc{CrossMean} uses $\alpha=0.90/0.50/0.90$.}
\end{table}

\begin{table}[ht]
\centering
\caption{Exactness, end-to-end single-GPU wall-clock breakdown, and rank-$64$ compression timing of \textsc{SLR-Merge}. Top: end-to-end runs with plain fold-back (Roll.--E2E) and within-run dense-vs.-$\mathcal{U}_B$ solve speedups (RHS/Bsub$\times$, Rel.\ Diff.). Bottom: rank-$64$ compression on one L4 using synthetic factors with each model's projection shapes ($r_B=192$). For the three factored methods, we timed a loop over all projections with factors already on the GPU (\texttt{float32}, reusing $L$) and report the median of three runs. For dense SVD, we multiplied each shape's median time by its number of occurrences and summed.}
\label{tab:speedup}
\begin{tabular}{@{}lrrrrrrrrr@{}}
\toprule
\textbf{Backbone ($d_{\mathrm{ff}}$)} & \textbf{Rel.\ Diff.} & \textbf{Roll.} & \textbf{Fwd} & \textbf{$U_B$ Basis} & \textbf{Chol.} & \textbf{Solve} & \textbf{Plain SVD} & \textbf{E2E} & \textbf{RHS/Bsub$\times$} \\
\midrule
Qwen2.5-3B ($11{,}008$) & $3.28\times 10^{-4}$ & 38.5s & 122.4s & 7.9s & 25.8s & 14.8s & 1.67s & \textbf{3.6m} & $5.8\times / 5.9\times$ \\
Llama-3.1-8B ($14{,}336$) & $1.53\times 10^{-4}$ & 88.9s & 329.3s & 28.8s & 101.9s & 197.5s & 1.94s & \textbf{12.6m} & $5.6\times / 3.2\times$ \\
Qwen2.5-7B ($18{,}944$) & $3.69\times 10^{-4}$ & 30.1s & 459.9s & 5.6s & 373.7s & 56.9s & 1.18s & \textbf{15.6m} & $6.6\times / 3.5\times$ \\
\midrule
\textbf{Compression Benchmark ($r_M=64$)} & \multicolumn{2}{r}{\textbf{Dense SVD}} & \multicolumn{2}{r}{\textbf{QR-Plain SVD}} & \multicolumn{2}{r}{\textbf{$\mathcal{U}_B$ Plain SVD}} & \multicolumn{2}{r}{\textbf{$\mathcal{U}_B$ Cholesky-SVD}} & \textbf{Chol.\ vs.\ Dense} \\
\midrule
Qwen2.5-3B ($36\times 7$ proj.) & \multicolumn{2}{r}{251.5s} & \multicolumn{2}{r}{1.59s} & \multicolumn{2}{r}{1.63s} & \multicolumn{2}{r}{\textbf{1.85s}} & $\mathbf{136\times}$ \\
Qwen2.5-7B ($28\times 7$ proj.) & \multicolumn{2}{r}{1414.4s} & \multicolumn{2}{r}{1.43s} & \multicolumn{2}{r}{1.46s} & \multicolumn{2}{r}{\textbf{2.24s}} & $\mathbf{632\times}$ \\
Llama-3.1-8B ($32\times 7$ proj.) & \multicolumn{2}{r}{2672.7s} & \multicolumn{2}{r}{1.67s} & \multicolumn{2}{r}{1.67s} & \multicolumn{2}{r}{\textbf{2.17s}} & $\mathbf{1{,}232\times}$ \\
\bottomrule
\end{tabular}
\end{table}

\begin{table}[ht]
\centering
\ificml\renewcommand{\arraystretch}{0.95}\fi
\caption{Summary test performance (\%) across serving regimes with $K=12$ and \texttt{dev}-selected settings (\textbf{All}: All-12; \textbf{R8}: Real-8; \textbf{G}: \textsc{GSM8K}). Bold marks the highest All-12 score per serving regime. Full 25 static baselines and \textsc{MMLU-Pro} appear in \Cref{tab:full-baselines}; router diagnostics in \Cref{tab:routers}; three-draw stability in \Cref{tab:multiseed}.}
\label{tab:main}
\begin{tabular}{@{}lrrrrrrrrr@{}}
\toprule
 & \multicolumn{3}{c}{\textbf{Qwen2.5-3B}} & \multicolumn{3}{c}{\textbf{Qwen2.5-7B}} & \multicolumn{3}{c}{\textbf{Llama-3.1-8B}} \\
\cmidrule(lr){2-4}\cmidrule(lr){5-7}\cmidrule(lr){8-10}
\textbf{Method} & \textbf{All} & \textbf{R8} & \textbf{G} & \textbf{All} & \textbf{R8} & \textbf{G} & \textbf{All} & \textbf{R8} & \textbf{G} \\
\midrule
Base Model / Solo Oracle (12 LoRAs) & 26.8/74.8 & 40.1/68.2 & 90.0 & 29.9/74.9 & 44.6/71.5 & 89.2 & 31.2/78.2 & 46.9/72.2 & 83.3 \\
Balanced Joint MTL (sup., $r_M=16$) & 71.84 & --- & 10.0 & 74.86 & --- & 22.5 & 76.49 & --- & 20.8 \\
\midrule
\multicolumn{10}{@{}l}{\emph{Strongest non-routing static baselines \& dynamic $12\times$-storage routers (full list in \Cref{tab:full-baselines}):}} \\
LiNeS + Best Spectral \citep{wang2024lines} & 47.87 & 59.45 & 16.7 & 52.38 & 64.36 & 20.0 & 51.76 & 59.04 & 1.7 \\
\textsc{SSR-Merge} (in-$\mathcal{V}_A$ OLS) \citep{wei2026ssrmerge} & \textbf{61.78} & 65.28 & 69.2 & \textbf{69.48} & 69.04 & 53.3 & \textbf{69.49} & 68.06 & 41.7 \\
\textsc{Arrow} (data-free router, $12\times$) \citep{ostapenko2024arrow} & 60.93 & 62.64 & 9.2 & 68.28 & 67.67 & 22.5 & 64.11 & 58.37 & 10.0 \\
Centroid thresh.\ / Top-1 ($12\times$)\textsuperscript{\dag} & 71.5/\textbf{74.5} & 65.4/68.2 & 85.8/11.7 & 69.7/\textbf{74.6} & 70.8/71.4 & 89.2/27.5 & 74.0/\textbf{78.0} & 70.9/72.1 & 83.3/10.8 \\
\midrule
\multicolumn{10}{@{}l}{\emph{Activation-space static mergers (uncompressed: rank $\le Kr$ or dense):}} \\
\textsc{RegMean++} ($\alpha=0.98$, prompt) & 65.83 & 66.99 & 50.8 & 72.24 & 70.86 & 21.7 & 74.58 & 70.70 & 43.3 \\
Rollout \textsc{CrossMean} (dense, non-$\mathcal{U}_B$) & \textbf{71.92} & 67.17 & 74.2 & 72.84 & 70.53 & 21.7 & \textbf{76.19} & 70.53 & 45.0 \\
\textsc{SLR-Merge} (uncompressed, $\mathcal{U}_B$)\textsuperscript{\ddag} & 70.97 & 66.95 & 55.0 & \textbf{74.40} & 70.82 & 21.7 & 76.00 & 70.18 & 43.3 \\
\midrule
\multicolumn{10}{@{}l}{\emph{Compressed single-LoRA serving (frozen $W_0$, one LoRA; $3\times$ / $12\times$ storage savings at $r_M=64 / 16$):}} \\
Rollout \textsc{CrossMean} LoRA $r_M=64$ (Plain) & 63.18 & 64.31 & 82.5 & 69.72 & 69.67 & 79.2 & 75.02 & 70.28 & 65.0 \\
\textsc{RegMean++} LoRA $r_M=64 / 16$ (Chol.) & 65.4/62.4 & 66.9/65.5 & 53.3/59.2 & 71.6/68.6 & 70.6/70.6 & 20.0/35.0 & 73.9/71.2 & 70.1/69.0 & 45.8/59.2 \\
\textsc{SLR-Merge} LoRA $r_M=64$ (Plain/Chol.) & 70.4/\textbf{70.6} & 66.9/66.9 & 59.2/55.8 & 73.4/\textbf{73.9} & 70.5/71.1 & 21.7/22.5 & \textbf{75.8}/75.7 & 70.3/70.2 & 47.5/45.8 \\
\textsc{SLR-Merge} LoRA $r_M=16$ (Plain/Chol.) & 67.2/66.8 & 65.6/65.6 & 64.2/62.5 & 70.6/70.7 & 70.5/70.2 & 63.3/43.3 & 73.6/72.8 & 69.4/68.7 & 70.0/66.7 \\
\midrule
\textsc{SLR-Merge} w/o \texttt{numglue\_ds} (uncomp., 11 tasks) & 72.32 & --- & 65.8 & 75.29 & --- & 77.5 & 77.10 & --- & 79.2 \\
\bottomrule
\end{tabular}

\vspace{2pt}
\parbox{\linewidth}{\centering\scriptsize \textsuperscript{\dag}Per-task 5th-percentile threshold (\texttt{OOD-p05} in \Cref{tab:routers}) vs.\ unthresholded Top-1; thresholded routes $120/120$ \textsc{GSM8K} items to the base model (3B $85.8\%$ vs.\ $90.0\%$ reflects separate runs). \textsuperscript{\ddag}Matched compression-suite run (\Cref{tab:multiseed} gives 3-draw means; \Cref{tab:full-baselines} gives 2-decimal scores).}
\end{table}

\begin{table}[ht]
\centering
\ificml\renewcommand{\arraystretch}{0.96}\fi
\caption{Complete $K=12$ baseline benchmark across Qwen2.5-3B, Qwen2.5-7B, and Llama-3.1-8B (\texttt{dev}-selected; M = \textsc{MMLU-Pro}, G = \textsc{GSM8K}). Bold marks best per serving regime.}
\label{tab:full-baselines}
\begin{tabular}{@{}lrrrrrrrrr@{}}
\toprule
 & \multicolumn{3}{c}{\textbf{Qwen2.5-3B}} & \multicolumn{3}{c}{\textbf{Qwen2.5-7B}} & \multicolumn{3}{c}{\textbf{Llama-3.1-8B}} \\
\cmidrule(lr){2-4}\cmidrule(lr){5-7}\cmidrule(lr){8-10}
\textbf{Method} & \textbf{Test} & \textbf{M} & \textbf{G} & \textbf{Test} & \textbf{M} & \textbf{G} & \textbf{Test} & \textbf{M} & \textbf{G} \\
\midrule
Base Model & 26.84 & 37.0 & \textbf{90.0} & 29.86 & 46.5 & \textbf{89.2} & 31.24 & 36.5 & \textbf{83.3} \\
Solo Oracle (12 separate LoRAs) & \textbf{74.83} & 33.2 & --- & \textbf{74.91} & 42.7 & --- & \textbf{78.19} & 34.9 & --- \\
Balanced Joint MTL (sup., $r_M=16$) & 71.84 & 38.0 & 10.0 & 74.86 & 39.5 & 22.5 & 76.49 & 35.0 & 20.8 \\
Balanced Joint MTL (sup., $r_M=64$) & 72.89 & 25.0 & 5.8 & --- & --- & --- & --- & --- & --- \\
\midrule
PRISM \citep{lee2026predicting} & 27.14 & 36.5 & 87.5 & 29.87 & 46.5 & 90.0 & 31.43 & 38.0 & 82.5 \\
NSC Merging \citep{lee2026labelfree} & 30.75 & 29.5 & 5.0 & --- & --- & --- & --- & --- & --- \\
\textsc{WUDI} (default) \citep{cheng2025whoever} & 33.28 & 15.0 & 5.0 & 33.71 & 30.5 & 10.0 & 39.15 & 21.0 & 5.8 \\
\textsc{WUDI-CFS} (\texttt{dev}-best) \citep{cheng2025whoever} & 43.24 & 34.0 & 13.3 & 44.44 & 44.5 & 21.7 & 40.90 & 38.5 & 9.2 \\
\textsc{CAT Merging} ($\lambda=1.0$) \citep{sun2025cat} & 36.55 & 17.0 & 5.8 & 42.87 & 36.0 & 8.3 & 43.89 & 25.5 & 7.5 \\
\textsc{CAT Merging} ($\lambda=0.25$) \citep{sun2025cat} & 42.19 & 38.0 & 63.3 & 47.05 & 43.0 & 40.0 & 47.59 & 36.5 & 61.7 \\
Model Soups \citep{wortsman2022model} & 38.64 & 38.0 & 64.2 & 43.66 & 44.5 & 78.3 & 44.09 & 37.0 & 71.7 \\
Core-CART \citep{choi2024cart} & 40.38 & 31.0 & 12.5 & 41.13 & 43.5 & 20.0 & 40.01 & 38.5 & 11.7 \\
Task Arithmetic \citep{ilharco2022editing} & 40.77 & 34.5 & 9.2 & 44.03 & 45.5 & 19.2 & 44.24 & 38.0 & 12.5 \\
DARE-TIES \citep{yu2023language} & 41.22 & 35.5 & 8.3 & 42.61 & 45.0 & 20.8 & 41.75 & 32.5 & 8.3 \\
TIES-Merging \citep{yadav2023tiesmerging} & 41.42 & 37.0 & 9.2 & 44.41 & 45.0 & 50.0 & 45.11 & 37.0 & 60.8 \\
Consensus-TA \citep{wang2024tall} & 41.90 & 38.0 & 7.5 & 44.46 & 44.5 & 56.7 & 44.76 & 37.0 & 60.0 \\
Core-Iso-CTS \citep{marczak2025no} & 44.18 & 35.0 & 6.7 & 47.15 & 45.5 & 44.2 & 45.38 & 38.0 & 8.3 \\
Core-Iso-C \citep{marczak2025no} & 44.60 & 34.0 & 7.5 & 47.18 & 45.5 & 40.8 & 46.26 & 38.0 & 68.3 \\
OPCM \citep{tang2025opcm} & 44.97 & 37.0 & 18.3 & 47.01 & 47.0 & 20.8 & 44.33 & 39.5 & 10.0 \\
Core-TSV-M \citep{gargiulo2024tsv} & 45.26 & 36.5 & 11.7 & 47.82 & 46.0 & 20.8 & 46.16 & 36.0 & 11.7 \\
LR-Merge / AIM + Core-Iso-C & 45.30/45.64 & 37.0/37.5 & 9.2/15.0 & --- & --- & --- & --- & --- & --- \\
KnOTS-TIES \citep{stoica2024model} & 47.11 & 33.5 & 7.5 & 49.49 & 46.0 & 22.5 & 49.33 & 38.5 & 12.5 \\
LiNeS + Best Spectral \citep{wang2024lines} & 47.87 & 35.5 & 16.7 & 52.38 & 44.0 & 20.0 & 51.76 & 36.0 & 1.7 \\
\textsc{CtM-TIES} ($r_M=16 / 64$) \citep{he2026compress} & 45.58/47.35 & 35.0/34.0 & 22.5/20.0 & 51.53/52.48 & 44.0/47.0 & 22.5/20.8 & 50.08/51.10 & 37.0/37.5 & 36.7/15.0 \\
\textsc{SSR-Merge} (in-$\mathcal{V}_A$ OLS, $\alpha=1.0$) \citep{wei2026ssrmerge} & \textbf{61.78} & 39.0 & 69.2 & \textbf{69.48} & 45.0 & 53.3 & \textbf{69.49} & 38.5 & 41.7 \\
Matched-$\alpha$ in-$\mathcal{V}_A$ \textsc{RegMean++} ($\alpha=0.95$) & 57.10 & 38.0 & 60.8 & 67.62 & 44.0 & 20.8 & 67.53 & 37.5 & 25.8 \\
\midrule
\textsc{SkillVec} ($\lambda=1.0 / 0.25$) \citep{sharma2026skillvec} & 53.92/42.65 & 29.5/35.5 & 6.7/85.0 & 61.52/50.45 & 44.5/43.0 & 20.0/70.0 & 58.86/51.81 & 35.0/38.0 & 7.5/69.2 \\
Diagonal Gram (solo inputs, parallel) & 39.30 & 36.0 & 63.3 & 43.98 & 44.0 & 76.7 & 45.41 & 36.5 & 73.3 \\
\textsc{RegMean} ($\alpha=0.8$, parallel) & 61.58 & 37.0 & 66.7 & --- & --- & --- & --- & --- & --- \\
\textsc{RegMean++} ($\alpha=0.98$, prompt) & 65.83 & 36.5 & 50.8 & 72.24 & 44.0 & 21.7 & 74.58 & 38.0 & 43.3 \\
\quad $\hookrightarrow$ Prompt \textsc{RegMean++} $r_M=64$ (Plain/Chol.) & 65.43/65.35 & 37.5/37.5 & 53.3/53.3 & 71.45/71.63 & 43.5/44.0 & 21.7/20.0 & 73.87/73.93 & 39.0/38.0 & 50.0/45.8 \\
\quad $\hookrightarrow$ Prompt \textsc{RegMean++} $r_M=16$ (Plain/Chol.) & 62.73/62.38 & 37.0/38.0 & 72.5/59.2 & 67.56/68.56 & 43.5/42.5 & 66.7/35.0 & 70.96/71.16 & 36.0/37.0 & 67.5/59.2 \\
\textsc{CrossMean} (prompt, $\alpha=0.90 / 0.35$; M,G at $0.90/0.35/0.90$) & 65.59/--- & 35.5 & 68.3 & 48.30/69.84 & 43.0 & 21.7 & 74.71/72.34 & 38.0 & 52.5 \\
Rollout \textsc{CrossMean} (dense, best $\alpha$) & \textbf{71.92} & 37.5 & 74.2 & 72.84 & 45.5 & 21.7 & \textbf{76.19} & 38.5 & 45.0 \\
\quad $\hookrightarrow$ Rollout \textsc{CrossMean} $r_M=96 / 64$ & 65.77/63.18 & 39.0/35.5 & 84.2/82.5 & 69.96/69.72 & 45.0/45.0 & 57.5/79.2 & 75.51/75.02 & 38.0/37.5 & 61.7/65.0 \\
\midrule
Uniform Rollouts (full) & 69.55 & 37.0 & 52.5 & 73.70 & 44.0 & 22.5 & 75.67 & 38.0 & 40.8 \\
\textsc{SLR-Merge} (full, $\mathcal{U}_B$-invariant) & 70.97 & 36.5 & 55.0 & \textbf{74.40} & 44.0 & 21.7 & 76.00 & 37.5 & 43.3 \\
\quad $\hookrightarrow$ \textsc{SLR-Merge} $r_M=64$ (Plain/Chol.) & 70.40/\textbf{70.58} & 36.5/36.5 & 59.2/55.8 & 73.37/\textbf{73.89} & 43.5/44.0 & 21.7/22.5 & \textbf{75.78}/75.66 & 37.0/38.0 & 47.5/45.8 \\
\quad $\hookrightarrow$ \textsc{SLR-Merge} $r_M=32$ (Plain/Chol.) & 69.27/69.12 & 37.5/37.0 & 61.7/60.0 & 72.08/72.95 & 43.5/43.0 & 30.8/22.5 & 75.28/75.14 & 38.0/38.5 & 57.5/51.7 \\
\quad $\hookrightarrow$ \textsc{SLR-Merge} $r_M=16$ (Plain/Chol.) & 67.23/66.83 & 37.0/36.0 & 64.2/62.5 & 70.59/70.72 & 41.5/42.5 & 63.3/43.3 & 73.61/72.81 & 37.5/39.0 & 70.0/66.7 \\
\bottomrule
\end{tabular}
\end{table}

\FloatBarrier
\subsection{Additional Controls, Routers, and Probes}
\label{app:controls}

\begin{table}[ht]
\centering
\caption{Top: prompt-Gram control with matched ridge rule, reporting All-12 (\%) and fraction of squared weight energy in $\mathcal{V}_A^\perp$. Bottom: mean participation ratio $\mathrm{PR}(G)$ and effective rank $\mathrm{eRank}(G):=\exp(H(\tilde{\lambda}))$ (entropy of normalized Gram eigenvalues) over sampled layers without outlier sinks ($\mathrm{PR}>2$; \Cref{tab:schur-full}). Projected to $d_{\mathrm{model}}=2048/3584/4096$, post-SwiGLU $\mathrm{PR}(G)$ is $1.3\times$--$3.7\times$ the \texttt{o\_proj} and pre-SwiGLU values.}
\label{tab:e1-control}
\begin{tabular}{@{}lrrr@{}}
\toprule
\textbf{Anisotropy / Schur (matched $\varepsilon$)} & \textbf{Qwen-3B} & \textbf{Qwen-7B} & \textbf{Llama-8B} \\
\midrule
Matched-$\alpha$ in-$\mathcal{V}_A$ ($\alpha=0.95$) & 57.10 (0.0\%) & 67.62 (0.0\%) & 67.53 (0.0\%) \\
Full ($\alpha=0.00$, pure diag) & 38.87 (7.0\%) & 43.81 (9.2\%) & 44.55 (10.0\%) \\
Full ($\alpha=0.00$, $\Delta W_\perp^\star \leftarrow 0$) & 38.42 (0.0\%) & 43.62 (0.0\%) & 44.24 (0.0\%) \\
Full ($\alpha=0.50$) & 60.37 (93.9\%) & 69.77 (94.6\%) & 72.13 (88.2\%) \\
Full ($\alpha=0.95$, matched $\varepsilon$) & 65.23 (94.7\%) & \textbf{72.72} (96.2\%) & 74.22 (94.1\%) \\
Full ($\alpha=0.95$, $\Delta W_\perp^\star \leftarrow 0$) & 41.34 (0.0\%) & 48.13 (0.0\%) & 45.99 (0.0\%) \\
Full ($\alpha=0.98$) & \textbf{65.67} (94.9\%) & 72.24 (96.3\%) & \textbf{74.58} (95.2\%) \\
\midrule
\textbf{SwiGLU Probe ($\mathrm{PR}(G)$ / eRank)} & \textbf{3B ($2048$)} & \textbf{7B ($3584$)} & \textbf{Llama-8B ($4096$)} \\
\midrule
\texttt{o\_proj} ($d_{\mathrm{model}}$) & 18.9 / 93 & 21.3 / 125 & 32.3 / 193 \\
\texttt{gate\_proj} (pre-SwiGLU) & 20.1 / 127 & 28.7 / 218 & 69.2 / 480 \\
\texttt{down\_proj} (PCA $\to d_{\mathrm{model}}$) & 62.5 / 276 & 67.0 / 339 & 91.4 / 606 \\
\texttt{down\_proj} (Orth.\ $\to d_{\mathrm{model}}$) & 70.3 / 320 & 75.9 / 407 & 99.0 / 664 \\
\texttt{down\_proj} (full $d_{\mathrm{ff}}$) & \textbf{72.1} / \textbf{464} & \textbf{77.3} / \textbf{587} & \textbf{100.4} / \textbf{932} \\
\bottomrule
\end{tabular}
\end{table}

\begin{table}[ht]
\centering
\caption{Schur-complement causal control, anchor cross-term ablation ($\alpha=0.95$, prompt-only; G = \textsc{GSM8K}; $\|\Delta W_\parallel^\star\|_F, \|\Delta W_\perp^\star\|_F$ are global Frobenius norms), and SwiGLU class-mean $R^2$ verification across all three backbones on the primary adapter sets. Rows 1--2 show matched-$\varepsilon$ controls (\Cref{tab:e1-control}); on 3B and Llama-8B, Knockout and low-rank $\Delta W_\perp^\star$ rows use the $\alpha=0.95$ causal-probe suite (matched-$\varepsilon$ on 7B); anchor rows use the \texttt{float32} Alpaca anchor suite ($\Pi_\perp := Q_\perp Q_\perp^\top$). Layer means average sampled layers with full-width \texttt{down\_proj} $\mathrm{PR} > 2$ (3B: layers $\{8,14,20,26,33\}$ excluding layer $2$; 7B: $\{2,7,12,17,22\}$ excluding layer $26$; Llama-8B: all six $\{2,8,14,19,25,30\}$).}
\label{tab:schur-full}
\begin{tabular}{@{}lrrrrrrrrrrrr@{}}
\toprule
 & \multicolumn{4}{c}{\textbf{Qwen2.5-3B}} & \multicolumn{4}{c}{\textbf{Qwen2.5-7B}} & \multicolumn{4}{c}{\textbf{Llama-3.1-8B}} \\
\cmidrule(lr){2-5}\cmidrule(lr){6-9}\cmidrule(lr){10-13}
\textbf{Condition} & \textbf{All} & \textbf{G} & $\|\Delta W_\parallel^\star\|_F$ & $\|\Delta W_\perp^\star\|_F$ & \textbf{All} & \textbf{G} & $\|\Delta W_\parallel^\star\|_F$ & $\|\Delta W_\perp^\star\|_F$ & \textbf{All} & \textbf{G} & $\|\Delta W_\parallel^\star\|_F$ & $\|\Delta W_\perp^\star\|_F$ \\
\midrule
Matched-$\alpha$ in-$\mathcal{V}_A$ \textsc{RegMean++} & 57.10 & 60.8 & 48.08 & 0.00 & 67.62 & 20.8 & 48.67 & 0.00 & 67.53 & 25.8 & 26.75 & 0.00 \\
Full-Space \textsc{RegMean++} & 65.23 & 55.8 & 28.65 & 121.50 & 72.72 & 21.7 & 25.61 & 129.67 & 74.22 & 41.7 & 11.03 & 44.11 \\
Knockout ($\Delta W_\perp^\star \leftarrow 0$) & 41.34 & 61.7 & 28.62 & 0.00 & 48.13 & 73.3 & 25.61 & 0.00 & 45.99 & 63.3 & 11.03 & 0.00 \\
Low-Rank $\Delta W_\perp^\star$ ($r=16$) & 62.79 & 52.5 & 28.62 & --- & 71.38 & 20.0 & 25.64 & 127.72 & 72.28 & 54.2 & 11.02 & --- \\
Low-Rank $\Delta W_\perp^\star$ ($r=32$) & 64.60 & 50.8 & 28.62 & --- & 71.75 & 21.7 & 25.64 & 129.36 & 73.63 & 51.7 & 11.02 & --- \\
Low-Rank $\Delta W_\perp^\star$ ($r=64$) & 65.03 & 55.0 & 28.62 & --- & 72.05 & 20.8 & 25.64 & 129.89 & 74.11 & 45.0 & 11.02 & --- \\
Projected Anchor ($\Pi_\perp \widehat{G}_0 \Pi_\perp, \beta=1$) & 65.62 & 53.3 & 23.82 & 116.52 & 68.27 & 24.2 & 61.26 & 437.39 & 74.18 & 40.8 & 9.75 & 42.35 \\
Projected Anchor ($\Pi_\perp \widehat{G}_0 \Pi_\perp, \beta=3$) & 65.25 & 54.2 & 24.63 & 108.43 & 71.09 & 20.8 & 27.11 & 284.76 & 74.04 & 39.2 & 9.83 & 39.37 \\
Full Anchor ($\widehat{G}_0, \beta=2$) & 64.57 & \textbf{71.7} & 27.23 & 114.56 & 70.56 & 23.3 & 24.55 & 123.48 & 73.36 & \textbf{55.8} & 10.43 & 40.58 \\
\midrule
\multicolumn{13}{@{}l}{\emph{SwiGLU class-mean $R^2$ (non-sink layer mean across 12 tasks; lower $R^2$ indicates flatter task dispersion):}} \\
\texttt{q\_proj} / \texttt{o\_proj} ($d_{\mathrm{model}}$) & \multicolumn{4}{r}{0.0404 / 0.0645} & \multicolumn{4}{r}{0.0367 / 0.0529} & \multicolumn{4}{r}{0.0548 / 0.0925} \\
\texttt{gate\_proj} (pre-SwiGLU) & \multicolumn{4}{r}{0.0463} & \multicolumn{4}{r}{0.0446} & \multicolumn{4}{r}{0.0589} \\
\texttt{down\_proj} (PCA $\to d_{\mathrm{model}}$ / full $d_{\mathrm{ff}}$) & \multicolumn{4}{r}{0.0235 / \textbf{0.0214}} & \multicolumn{4}{r}{0.0193 / \textbf{0.0177}} & \multicolumn{4}{r}{0.0450 / \textbf{0.0418}} \\
\bottomrule
\end{tabular}
\end{table}

\begin{table}[ht]
\centering
\caption{Dynamic router diagnostics vs.\ static single-LoRA \textsc{SLR-Merge} ($K=12$; Mem.\ = adapter footprint relative to one $r=16$ LoRA: $1\times = 60/81/84$ MB [$12\times$ savings], $4\times = 239/323/336$ MB [$3\times$ savings], $12\times = 718/969/1{,}007$ MB on 3B/7B/Llama-8B; Rt\% = in-domain routing accuracy; G ($\to$NG) = \textsc{GSM8K} \% and fraction routed to \texttt{numglue\_ds}; Centroid prefill latency $5.6/11.6/11.5$ ms/prompt).}
\label{tab:routers}
\begin{tabular}{@{}lcrrrrrrrrr@{}}
\toprule
 & & \multicolumn{3}{c}{\textbf{Qwen2.5-3B}} & \multicolumn{3}{c}{\textbf{Qwen2.5-7B}} & \multicolumn{3}{c}{\textbf{Llama-3.1-8B}} \\
\cmidrule(lr){3-5}\cmidrule(lr){6-8}\cmidrule(lr){9-11}
\textbf{Method} & \textbf{Mem.} & \textbf{Test} & \textbf{Rt\%} & \textbf{G ($\to$NG)} & \textbf{Test} & \textbf{Rt\%} & \textbf{G ($\to$NG)} & \textbf{Test} & \textbf{Rt\%} & \textbf{G ($\to$NG)} \\
\midrule
\textsc{Arrow} (zero-data, in-$\mathcal{V}_A$) & $12\times$ & 60.93 & --- & 9.2 (---) & 68.28 & --- & 22.5 (---) & 64.11 & --- & 10.0 (---) \\
Centroid (global OOD-p05) & $12\times$ & 70.79 & 96.1 & 65.8 (25\%) & 69.51 & 91.5 & 61.7 (46\%) & 71.09 & 92.5 & 83.3 (0\%) \\
Centroid (per-task OOD-p05) & $12\times$ & 71.47 & 93.7 & \textbf{85.8} (0\%) & 69.74 & 91.3 & \textbf{89.2} (0\%) & 74.02 & 94.3 & \textbf{83.3} (0\%) \\
Centroid (Top-1) & $12\times$ & 74.52 & 99.8 & 11.7 (100\%) & 74.62 & 99.9 & 27.5 (100\%) & 78.03 & 99.8 & 10.8 (99\%) \\
\midrule
\textsc{SLR-Merge} LoRA $r_M=16$ (Chol.) & $\mathbf{1\times}$ & 66.83 & --- & 62.5 (---) & 70.72 & --- & 43.3 (---) & 72.81 & --- & 66.7 (---) \\
\textsc{SLR-Merge} LoRA $r_M=64$ (Chol.) & $4\times$ & \textbf{70.58} & --- & 55.8 (---) & \textbf{73.89} & --- & 22.5 (---) & \textbf{75.66} & --- & 45.8 (---) \\
\bottomrule
\end{tabular}
\end{table}

\begin{table}[ht]
\centering
\caption{Nested $K$-scaling sequence on Qwen2.5-3B (TA = Task Arithmetic, RM++ = prompt \textsc{RegMean++}, SLR = \textsc{SLR-Merge}; compressed $r_M=16$ columns use $\mathcal{U}_B$-factored plain SVD; V$_\perp$\% = $\mathcal{V}_A^\perp$ weight energy share of \textsc{SLR-Merge}; SV$_{16}$\% = top-16 singular-value energy share).}
\label{tab:kscaling}
\begin{tabular}{@{}lrrrrrrrrrr@{}}
\toprule
\textbf{$K$} & \textbf{Solo} & \textbf{TA} & \textbf{Core-Iso-C} & \textbf{KnOTS-TIES} & \textbf{RM++ full} & \textbf{RM++ $r_M=16$} & \textbf{SLR full} & \textbf{SLR $r_M=16$} & \textbf{V$_\perp$\%} & \textbf{SV$_{16}$\%} \\
\midrule
$K=2$ & 78.00 & 77.00 & 56.75 & 77.00 & 76.50 & 76.25 & \textbf{77.75} & 76.75 & 98.4\% & 99.9\% \\
$K=4$ & 69.75 & 55.50 & 52.12 & 64.62 & 69.00 & 68.50 & \textbf{69.50} & 69.12 & 98.1\% & 99.8\% \\
$K=8$ & 71.34 & 36.27 & 38.73 & 41.56 & 63.74 & 61.43 & \textbf{68.49} & 65.21 & 96.4\% & 99.1\% \\
$K=12$ & 74.83 & 40.77 & 44.60 & 47.11 & 65.91\textsuperscript{\dag} & 62.68 & \textbf{71.14} & 67.37 & 94.5\% & ---\textsuperscript{\dag} \\
\bottomrule
\end{tabular}

\vspace{2pt}
\parbox{\linewidth}{\centering\scriptsize \textsuperscript{\dag}$K=12$ RM++ full comes from the single-run prompt \textsc{RegMean++} compression sweep (re-solved full: $65.91\% / 72.33\% / 74.10\%$ on 3B/7B/Llama-8B; prompt RM++ SV$_{16}$: $98.1\% / 96.1\% / 94.1\%$, not logged separately for SLR at $K=12$).}
\end{table}

\begin{table}[ht]
\centering
\caption{Matched \texttt{float64} $\mathcal{U}_B$-factored calibration ablation (3B ablation suite: reference \textsc{SLR-Merge} $71.14\%$ vs.\ $70.97\%$ in \Cref{tab:main}, within 3-seed variance), zero-prompt controls \citep{williams2025selfcalibration}, and optional Alpaca anchor ($\beta>0$, dense \texttt{float32}) on Qwen2.5-3B ($\alpha=0.98$, $n_{\mathrm{cal}}=48$; CW-QA = \texttt{closed\_world\_qa}, MMLU = \textsc{MMLU-Pro}).}
\label{tab:ablation}
\begin{tabular}{@{}lrrrr@{}}
\toprule
\textbf{Calibration Configuration (Qwen2.5-3B, $\alpha=0.98$)} & \textbf{Test} & \textbf{CW-QA} & \textbf{MMLU} & \textbf{GSM8K} \\
\midrule
Zero-prompt self-calibration (BOS-only, $T=1.0$, $48 \times 64$ tok) & 40.72 & 0.0 & 37.0 & 59.2 \\
Zero-prompt self-calibration (Asst.\ prefix, $T=1.0$, $48 \times 64$ tok) & 43.07 & 0.0 & 37.0 & 26.7 \\
\midrule
\textsc{RegMean++} (prompt baseline, $\mathcal{U}_B$-factored) & 65.49 & 29.2 & 36.5 & 50.8 \\
Prompt + \texttt{SeqNorm} ($\mathcal{U}_B$-factored) & 65.95 & 31.7 & 37.0 & 54.2 \\
Prompt + \texttt{Ans $4\times$} ($\mathcal{U}_B$-factored) & 66.27 & 33.3 & 36.5 & 52.5 \\
Prompt + \texttt{SeqNorm} + \texttt{Ans $4\times$} ($\mathcal{U}_B$-factored) & 66.30 & 33.3 & 37.0 & 55.0 \\
Uniform Rollouts (equal token weights, $\mathcal{U}_B$-factored) & 69.55 & 55.8 & 37.0 & 52.5 \\
Rollouts + \texttt{SeqNorm} + \texttt{Ans $4\times$} ($\mathcal{U}_B$-factored) & 70.49 & 60.0 & 36.0 & 55.0 \\
\textsc{SLR-Merge}: Balanced $\tfrac{1}{2}(G_i^{\mathrm{pre}}+G_i^{\mathrm{dec}})$ ($\mathcal{U}_B$-factored) & \textbf{71.14} & \textbf{65.8} & 36.5 & 55.8 \\
\midrule
\emph{Optional Alpaca anchor ($\beta > 0$, dense \texttt{float32} with heuristic rollout weights):} & & & & \\
\textsc{RegMean++} (prompt) + Alpaca rollouts ($\beta=4$) & 64.58 & 20.8 & \textbf{38.5} & 75.0 \\
Rollouts + Alpaca prompt-only ($\beta=4$) & 69.73 & 51.7 & 36.0 & 74.2 \\
Rollouts + Alpaca rollouts ($\beta=2 / \beta=4$) & 69.40 / 69.15 & 52.5 / 50.0 & 37.0 / \textbf{38.5} & 75.8 / \textbf{79.2} \\
\bottomrule
\end{tabular}
\end{table}

\begin{table}[ht]
\centering
\caption{Hyperparameter sensitivity of \textsc{SLR-Merge} on Qwen2.5-3B (matched 3B ablation suite; varying one default around $\alpha=0.98$, $n_{\mathrm{cal}}=48$, $L_{\mathrm{roll}}=24$; 12-task Test \%).}
\label{tab:sens}
\begin{tabular}{@{}lrlrlr@{}}
\toprule
\multicolumn{2}{c}{\textbf{Damping $\alpha$}} & \multicolumn{2}{c}{\textbf{Prompts / task $n_{\mathrm{cal}}$}} & \multicolumn{2}{c}{\textbf{Rollout length $L_{\mathrm{roll}}$}} \\
\cmidrule(lr){1-2}\cmidrule(lr){3-4}\cmidrule(lr){5-6}
Value & Test (\%) & Value & Test (\%) & Value & Test (\%) \\
\midrule
$0.90$ & 70.45 & $16$ & 68.44 & $8$ & \textbf{71.17} \\
$0.95$ & 70.65 & $\mathbf{48}$ (def.) & 71.14 & $\mathbf{24}$ (def.) & 71.14 \\
$\mathbf{0.98}$ (def.) & \textbf{71.14} & $96$ & \textbf{71.41} & $64$ & 70.76 \\
$0.99$ & 70.81 & --- & --- & --- & --- \\
\bottomrule
\end{tabular}
\end{table}

\subsection{Optional Off-Domain Anchoring}
\label{app:anchor}
Adding a zero-target anchor $+\beta \operatorname{tr}(\Delta W \widehat{G}_0 \Delta W^\top)$ injects $-\beta \Delta W_\parallel^\star G_{0,\parallel\perp} G_{\perp\perp}^{-1}$ into $\Delta W_\perp^\star$ (\Cref{app:proofs}).
In our Stanford Alpaca \citep{taori2023alpaca} runs (\Cref{tab:schur-full}), the projected anchor $\Pi_\perp \widehat{G}_0 \Pi_\perp$ (which removes the parallel block and both cross-blocks) yielded \textsc{GSM8K} $53.3\%$--$54.2\%$ on 3B and $39.2\%$--$40.8\%$ on Llama-8B ($\beta \in \{1,3\}$), whereas the full anchor $\widehat{G}_0$ ($\beta=2$) gave higher \textsc{GSM8K} scores of $71.7\%$ (3B) and $55.8\%$ (Llama-8B).
On 3B (dense \texttt{float32} heuristic-rollout suite, \Cref{tab:ablation}), Alpaca rollouts ($\beta=4$) reduced off-domain \textsc{GSM8K} decoding drift ($\|\Delta W_M x\|_2^2$) by $2.91\times$ ($19.32 \to 6.63$) and reached $79.2\%$ \textsc{GSM8K} (\textsc{MMLU-Pro} $38.5\%$) at $69.15\%$ All-12 ($-1.34$ pp vs.\ the matched $70.49\%$ heuristic-rollout baseline; $-2.0$ pp vs.\ balanced $71.14\%$).
On 7B (dense \texttt{float32} heuristic-rollout check), Alpaca anchoring left \textsc{GSM8K} at $19.2\%$ while reducing 12-task accuracy by $2.22$ pp ($73.91\% \to 71.69\%$).

\subsection{Diagnostic Probes and Filter Selectivity}
\label{app:probes}

To avoid \texttt{bfloat16} artifacts \citep{zhu2026reading}, we run diagnostic probes in \texttt{float32} on Qwen2.5-3B alongside held-out \texttt{down\_proj} prefill-vs-decode cosines across all three backbones:
(i)~\emph{Per-layer prefill-vs-decode cosines in \texttt{down\_proj} (\Cref{fig:ablation}a):} $0.079, 0.113, 0.118, 0.358$ (3B layers 6, 18, 30, 35); $0.0008, 0.128, 0.162, 0.426$ (7B layers 4, 13, 22, 27); and $0.157, 0.204, 0.305, 0.246$ (Llama-8B layers 4, 15, 26, 31).
(ii)~\emph{Cross-firing \& $O(K)$ scaling:} off-domain activation cross-firing $\|\Delta W_i X_j\|_F / \|\Delta W_i X_i\|_F \in [0.732, 0.981]$ despite pairwise weight cosines $\le 0.0039$, while $83\%$--$89\%$ of inter-task separation in \texttt{gate\_proj} lies in $\mathcal{V}_A^\perp$; late-layer deltas align positively ($\cos = +0.56$), amplifying the coherent energy ratio $\eta_{\mathrm{late}}(K) = \|\sum_{k=1}^K \Delta h_k\|_F^2 / \sum_{k=1}^K \|\Delta h_k\|_F^2$ (layers 24--35) from $1.75 \to 2.89 \to 5.29 \to 7.09$ across $K \in \{2,4,8,12\}$.
(iii)~\emph{Ruled-out hypotheses:} restoring base RMS norms on Task Arithmetic ($\lambda=0.25$) shifts accuracy by $0.0$ to $-50.0$ pp; oracle valid-label masking at the output head recovers $0.0$ pp on \texttt{closed\_world\_qa}, $-1.3$ pp on \texttt{banking77}, and $-11.3$ pp on \texttt{clinc\_oos}, ruling out output-head competition as the primary bottleneck.
(iv)~\emph{Non-promptable $K=2$ control:} on synthetic entity recall $A$ ($97.5\%$ solo) and secret 3-step \texttt{VEX-AUDIT} arithmetic $B$ ($100\%$ solo, $\cos(\Delta W_A, \Delta W_B) = 0.00284$), off-domain cross-firing hits $87\%$ in hidden state and $104\%$ in logits; every non-routing merger collapses $B$ to $0.0\%$ (Core-Iso-C flips to $0\%, 100\%$), parallel \textsc{RegMean} fails $B=0.0\%$, and only sequential \textsc{RegMean++} preserves both ($A=80.0\%, B=100.0\%$).

\FloatBarrier
\subsection{Per-Task Benchmarks}
\label{app:pertask}

\begin{table}[ht]
\centering
\caption{Per-task test performance (exact-match or MCQ accuracy \%; ROUGE-L for \texttt{meetingbank}) and solo LoRA Frobenius norm across all three backbones. Tasks marked \textsuperscript{*} form the zero-base subset \textbf{ZB-4}; the remaining eight tasks form \textbf{Real-8}.}
\label{tab:tasks}
\begin{tabular}{@{}lrrrrrrrrr@{}}
\toprule
 & \multicolumn{3}{c}{\textbf{Qwen2.5-3B}} & \multicolumn{3}{c}{\textbf{Qwen2.5-7B}} & \multicolumn{3}{c}{\textbf{Llama-3.1-8B}} \\
\cmidrule(lr){2-4}\cmidrule(lr){5-7}\cmidrule(lr){8-10}
\textbf{Task} & \textbf{Base} & \textbf{Solo} & $\|\Delta W_i\|_F$ & \textbf{Base} & \textbf{Solo} & $\|\Delta W_i\|_F$ & \textbf{Base} & \textbf{Solo} & $\|\Delta W_i\|_F$ \\
\midrule
\texttt{banking77}\textsuperscript{*} (77-way intent) & 1.0 & 82.0 & 11.60 & 0.0 & 86.0 & 14.16 & 0.0 & 84.5 & 13.41 \\
\texttt{clinc\_oos}\textsuperscript{*} (151-way intent) & 0.5 & 91.0 & 11.37 & 1.5 & 89.0 & 13.48 & 0.0 & 88.0 & 13.14 \\
\texttt{fomc} (Fed policy stance) & 20.0 & 65.5 & 8.88 & 31.5 & 71.0 & 10.33 & 32.5 & 68.0 & 10.31 \\
\texttt{c\_stance} (stance class.) & 51.5 & 64.0 & 9.17 & 66.5 & 61.0 & 10.70 & 58.5 & 58.0 & 9.24 \\
\texttt{numglue\_ds} (arith.\ word QA) & 0.0 & 54.3 & 10.40 & 0.0 & 61.0 & 12.52 & 5.5 & 62.2 & 12.45 \\
\texttt{trec\_qc}\textsuperscript{*} (50-way question) & 0.0 & 88.5 & 10.66 & 0.0 & 89.5 & 11.81 & 0.0 & 89.0 & 12.32 \\
\texttt{scienceqa} (science MCQ) & 73.5 & 85.5 & 18.03 & 81.5 & 90.5 & 19.99 & 91.0 & 93.0 & 13.87 \\
\texttt{medqa} (USMLE MCQ) & 50.0 & 56.5 & 9.51 & 61.0 & 63.5 & 11.13 & 64.5 & 66.5 & 9.80 \\
\texttt{emotion} (6-way emotion) & 43.5 & 86.5 & 9.53 & 38.5 & 85.5 & 11.39 & 43.5 & 88.5 & 10.36 \\
\texttt{sql\_create} (text-to-SQL EM) & 61.0 & 75.0 & 9.13 & 56.0 & 78.5 & 10.21 & 58.0 & 80.0 & 10.44 \\
\texttt{meetingbank} (ROUGE-L) & 21.1 & 58.4 & 15.00 & 21.8 & 60.9 & 18.27 & 21.4 & 61.4 & 14.98 \\
\texttt{closed\_world\_qa}\textsuperscript{*} (synthetic) & 0.0 & 90.8 & 14.63 & 0.0 & 62.5 & 17.44 & 0.0 & 99.2 & 17.74 \\
\midrule
\textbf{Real-8 Mean} & 40.07 & 68.21 & 11.21 & 44.60 & 71.49 & 13.07 & 46.86 & 72.19 & 11.43 \\
\textbf{ZB-4 Mean}\textsuperscript{*} & 0.38 & 88.08 & 12.07 & 0.38 & 81.75 & 14.22 & 0.00 & 90.17 & 14.15 \\
\textbf{12-Task Mean} & \textbf{26.84} & \textbf{74.83} & \textbf{11.49} & \textbf{29.86} & \textbf{74.91} & \textbf{13.45} & \textbf{31.24} & \textbf{78.19} & \textbf{12.34} \\
\bottomrule
\end{tabular}
\end{table}

\begin{table}[ht]
\centering
\caption{Per-task merged test performance (\%) comparing matched prompt \textsc{RegMean++} (RM++), dense Rollout \textsc{CrossMean} (R-CM, \texttt{dev}-best $\alpha$), and \textsc{SLR-Merge} (SLR; matching \Cref{tab:main}), with explicit \textbf{Real-8}, \textbf{ZB-4}, and \textbf{Real-11} sub-means.}
\label{tab:pertask-merged}
\begin{tabular}{@{}lrrrrrrrrr@{}}
\toprule
 & \multicolumn{3}{c}{\textbf{Qwen2.5-3B}} & \multicolumn{3}{c}{\textbf{Qwen2.5-7B}} & \multicolumn{3}{c}{\textbf{Llama-3.1-8B}} \\
\cmidrule(lr){2-4}\cmidrule(lr){5-7}\cmidrule(lr){8-10}
\textbf{Task} & \textbf{RM++} & \textbf{R-CM} & \textbf{SLR} & \textbf{RM++} & \textbf{R-CM} & \textbf{SLR} & \textbf{RM++} & \textbf{R-CM} & \textbf{SLR} \\
\midrule
\texttt{banking77}\textsuperscript{*} & 64.5 & \textbf{81.0} & 77.5 & 82.5 & 83.5 & \textbf{85.0} & 73.5 & \textbf{81.5} & \textbf{81.5} \\
\texttt{clinc\_oos}\textsuperscript{*} & 77.0 & \textbf{85.5} & 85.0 & 80.5 & 82.5 & \textbf{83.5} & 77.0 & \textbf{81.0} & \textbf{81.0} \\
\texttt{fomc} & 66.0 & \textbf{67.5} & 66.5 & 69.5 & \textbf{71.0} & 69.5 & 66.0 & \textbf{67.0} & 66.0 \\
\texttt{c\_stance} & \textbf{63.5} & 62.0 & 60.5 & \textbf{61.5} & 60.0 & 61.0 & \textbf{57.5} & 55.5 & 56.5 \\
\texttt{numglue\_ds} & \textbf{53.0} & 52.4 & \textbf{53.0} & \textbf{58.5} & \textbf{58.5} & \textbf{58.5} & \textbf{62.2} & 61.0 & 61.6 \\
\texttt{trec\_qc}\textsuperscript{*} & 80.0 & \textbf{90.0} & 88.5 & 89.5 & 90.5 & \textbf{91.0} & 83.0 & 87.5 & \textbf{88.0} \\
\texttt{scienceqa} & 85.5 & 85.5 & \textbf{87.0} & \textbf{91.0} & 90.5 & \textbf{91.0} & 91.0 & \textbf{92.0} & 91.0 \\
\texttt{medqa} & 56.5 & \textbf{57.5} & 56.5 & 66.5 & 65.0 & \textbf{67.0} & \textbf{66.5} & 65.0 & 65.0 \\
\texttt{emotion} & 77.5 & \textbf{78.5} & 77.0 & 81.5 & \textbf{82.5} & 81.0 & 80.5 & \textbf{82.5} & 80.5 \\
\texttt{sql\_create} & 74.0 & 74.5 & \textbf{75.5} & \textbf{78.0} & 76.5 & \textbf{78.0} & 79.5 & 80.0 & \textbf{80.5} \\
\texttt{meetingbank} & \textbf{59.9} & 59.4 & 59.5 & 60.3 & 60.2 & \textbf{60.5} & \textbf{62.4} & 61.3 & 60.4 \\
\texttt{closed\_world\_qa}\textsuperscript{*} & 32.5 & \textbf{69.2} & 65.0 & 47.5 & 53.3 & \textbf{66.7} & 95.8 & \textbf{100.0} & \textbf{100.0} \\
\midrule
\textbf{Real-8 Mean} & 66.99 & \textbf{67.17} & 66.95 & \textbf{70.86} & 70.53 & 70.82 & \textbf{70.70} & 70.53 & 70.18 \\
\textbf{ZB-4 Mean}\textsuperscript{*} & 63.50 & \textbf{81.42} & 79.00 & 75.00 & 77.46 & \textbf{81.54} & 82.33 & 87.50 & \textbf{87.62} \\
\textbf{Real-11 Mean} & 68.86 & \textbf{72.17} & 71.51 & 74.49 & 74.61 & \textbf{75.10} & 72.65 & \textbf{74.02} & 73.81 \\
\textbf{12-Task Mean} & 65.83 & \textbf{71.92} & 70.97 & 72.24 & 72.84 & \textbf{74.40} & 74.58 & \textbf{76.19} & 76.00 \\
\bottomrule
\end{tabular}
\end{table}

\end{document}